\RequirePackage[svgnames]{xcolor}
\documentclass[11pt,logo,letterpaper]{berkeley}
\usepackage[numbers,sort&compress]{natbib}
\usepackage[all]{hypcap}
\usepackage{algorithm}
\usepackage{algorithmicx}
\usepackage{algpseudocode}
\usepackage{bigstrut}
\usepackage{mathtools}
\usepackage{mathrsfs}
\DeclareFontFamily{U}{rsfs}{\skewchar\font127}
\DeclareFontShape{U}{rsfs}{m}{n}{%
  <-6> rsfs5
  <6-8> rsfs7
  <8-> rsfs10
}{}
\usepackage{nicefrac}
\usepackage{dsfont}
\usepackage{subcaption}
\usepackage{cleveref}
\usepackage{wrapfig}
\usepackage{lipsum}
\usepackage{stackengine}
\usepackage{tikz}
\usepackage{rotating}
\usepackage{longtable}
\usepackage{etoolbox}

\hypersetup{hypertexnames=false}
\newcommand{\modelname}{MIND-EEG}

\makeatletter
\@ifpackagelater{microtype}{2025/02/12}{}{%
  \long\def\MT@skip@showhyphens@check#1[#2]#3{}%
  \long\def\MT@skip@showhyphens@starcheck*#1[#2]#3{}%
  \patchcmd{\MT@setup@expansion}
    {\MT@exp@cs\CheckCommand{showhyphens }}
    {\MT@exp@cs\MT@skip@showhyphens@check{showhyphens }}{}{}%
  \patchcmd{\MT@setup@expansion}
    {\CheckCommand*\showhyphens}
    {\MT@skip@showhyphens@starcheck*\showhyphens}{}{}%
}
\makeatother

\tcbuselibrary{most}

\definecolor{blanchedalmond}{rgb}{1.0, 0.92, 0.8}
\definecolor{carmine}{rgb}{0.59, 0.0, 0.09}
\definecolor{lightblue}{rgb}{0.22,0.45,0.70}%

\renewcommand{\mathbf}{\boldsymbol}

\makeatletter
\def\Ddots{\mathinner{\mkern1mu\raise\p@
\vbox{\kern7\p@\hbox{.}}\mkern2mu
\raise4\p@\hbox{.}\mkern2mu\raise7\p@\hbox{.}\mkern1mu}}
\makeatother

\definecolor{amaranth}{rgb}{0.9, 0.17, 0.31}
\definecolor{antiquebrass}{rgb}{0.8, 0.58, 0.46}
\definecolor{antiquefuchsia}{rgb}{0.57, 0.36, 0.51}
\definecolor{chromeyellow}{rgb}{0.31, 0.47, 0.26}

\newtcolorbox{AIbox}[2][]{aibox,title=#2,#1}
\definecolor{lightblue}{rgb}{0.22,0.45,0.70}%
\definecolor{Gray}{gray}{0.95}
\definecolor{Cornsilk}{rgb}{1.0, 0.97, 0.86}
\definecolor{BestCellBlue}{HTML}{E8E2F6}
\DeclareRobustCommand{\captionbest}[1]{\begingroup\setlength{\fboxsep}{1pt}\colorbox{BestCellBlue}{\footnotesize\textbf{#1}}\endgroup}
\renewcommand{\titlefont}{\centering\color{TikTokPink}\normalfont\bfseries\fontsize{17}{20}\selectfont}

\renewcommand{\headrule}{\color{TikTokPink}\DefaultHeadRule}

\title{%
  \begin{tabular}{@{}c@{\hspace{0.35em}}c@{}}
    \raisebox{-0.30\height}{\includegraphics[height=1.12cm]{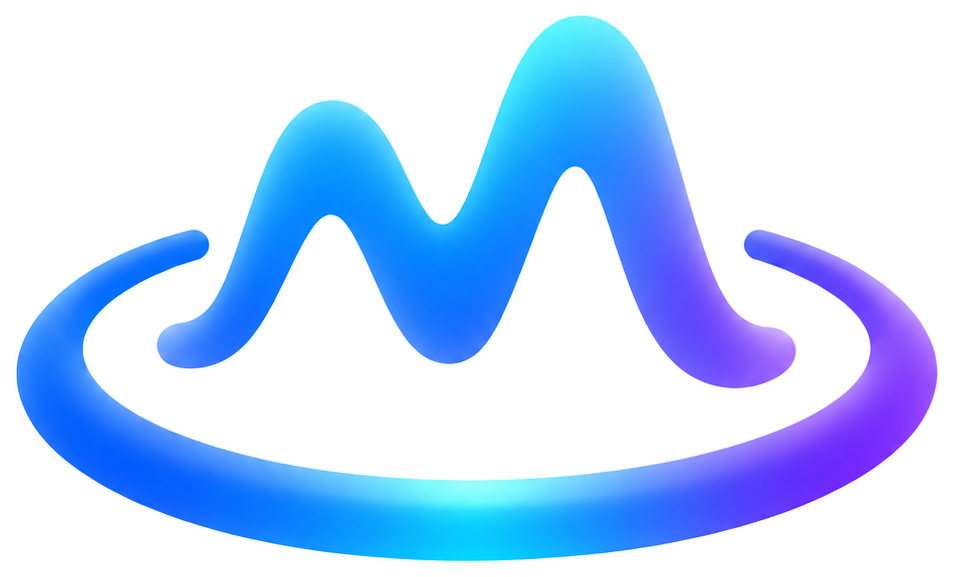}} &
    \begin{tabular}{c}
      MIND-EEG: Scaling EEG Foundation Models \\ with 800k Hours of Heterogeneous Data 
    \end{tabular}
  \end{tabular}
}

\runningtitle{MIND-EEG: Scaling EEG Foundation Models to 800,000 Hours}

\renewcommand\Affilfont{\centering\normalfont\fontsize{10}{14}\selectfont}

\author{
  Zhige Chen$^{1}$,
  Zehao Liu$^{1}$,
  Chengxuan Qin$^{2,3}$,
  Rui Yang$^{3}$,
  Kay Chen Tan$^{1}$,
  Jibin Wu$^{1}$
}

\affil{$^{1}$Department of Data Science and Artificial Intelligence, The Hong Kong Polytechnic University \\
  $^{2}$Department of Computer Science, University of Liverpool \\
  $^{3}$Academy of Artificial Intelligence and Advanced Technology, Xi'an Jiaotong-Liverpool University}

\correspondingauthor{The first three authors contribute equally. Corresponding author: Jibin Wu, \href{mailto:jibin.wu@polyu.edu.hk}{jibin.wu@polyu.edu.hk}}

\begin{document}

\begin{abstract}

Whether electroencephalography (EEG) foundation models (FMs) improve consistently with increasing pretraining data and model capacity remains an open question. Recent benchmarks support the benefits of data scaling but reveal no consistent relationship between parameter count and downstream performance across existing models. Here, we introduce \modelname{}, a topography-aware EEG FM, and demonstrate favorable scaling along both dimensions. We pretrain \modelname{} on approximately 800,000 hours of heterogeneous EEG data from 353 datasets, constituting, to our knowledge, the largest reported multi-domain pretraining corpus for a general-purpose EEG FM. Across 20 downstream datasets and 20 comparison models, \modelname{} achieves the highest performance of both cross-subject and within-subject evaluations. Scaling experiments reveal that increasing pretraining data from 56k to 800k hours improves cross-subject balanced accuracy by 3.5\%, while increasing model capacity from 18M to 108M parameters improves balanced accuracy by 5.1\%. These gains demonstrate that both larger pretraining datasets and greater model capacity can strengthen downstream generalization. Together, our findings establish large-scale heterogeneous pretraining as an effective approach to EEG representation learning and provide empirical support for further scaling EEG FMs. We will release the code and pretrained checkpoints to support reproducible evaluation and further investigation of EEG scaling at \href{https://mind.eeg.fm}{mind.eeg.fm}.

\end{abstract}

\maketitle

\section{Introduction}
\label{sec:intro}

\begin{figure}[h]
  \centering
  \includegraphics[width=\textwidth]{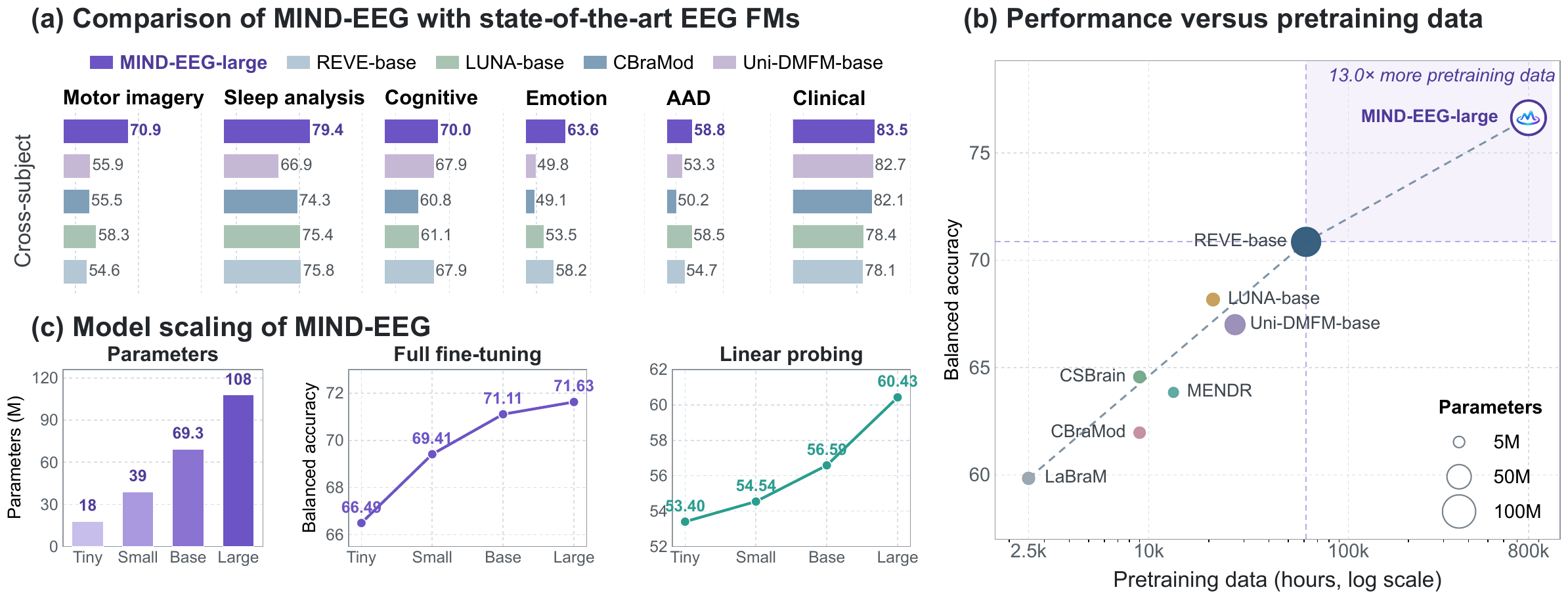}
  \caption{(a) Comparison of \modelname{} with state-of-the-art EEG FMs. (b) Performance versus pretraining data. (c) Model scaling of \modelname.}
  \label{fig:pretraining_data}
\end{figure}

EEG FMs aim to learn transferable representations from large-scale EEG signals, providing a shared basis for diverse EEG research and applications~\cite{jiang2024large,el2025reve,wang2025cbramod}. By transferring pretrained representations to downstream tasks, these models seek to improve predictive performance and reduce reliance on task-specific labeled data~\cite{jiang2024large}. However, whether their downstream benefits consistently increase with pretraining data volume and model capacity remains unclear~\cite{yang2026areeeg}. Establishing these relationships is essential for guiding data collection, model design, and the allocation of pretraining resources.

Recent benchmarks provide growing evidence for the value of EEG pretraining while leaving important scaling questions unresolved~\cite{chen2026eegarena,xiong2025eegfmbench,lu2026omnieeg}. OmniEEG-Bench reports an association between greater pretraining dataset diversity and stronger downstream performance~\cite{lu2026omnieeg}, while EEG-Arena demonstrates sustained gains from increasing pretraining data under a fixed architecture~\cite{chen2026eegarena}. By contrast, EEG-Arena finds no consistent positive relationship between parameter count and downstream performance across existing EEG FMs. Compared to model architecture design~\cite {yang2026areeeg}, increasing the data scale and diversity of the pretraining corpus is thus the most crucial issue for enhancing the generalization ability of EEG FMs.


However, existing EEG FMs are still limited by the scale and diversity of their pretraining data~\cite{yang2026areeeg}. The scale of the pretraining data used by representative EEG FMs are illustrated in Figure~\ref{fig:pretraining_data}. Since 2024, recent efforts have increased the pretraining scale from 2.5k hours~\cite{jiang2024large} to approximately 80k hours~\cite{kim2026spera}. Nevertheless, available recordings remain distributed across datasets with different electrode configurations, sampling rates, populations, and experimental paradigms~\cite{yang2026areeeg}. Expanding pretraining thus requires more than aggregating recordings: models must accommodate heterogeneous spatial and temporal inputs while preserving meaningful relationships among electrode configurations and signal timings.

To address these challenges, we introduce \modelname{}, a topography-aware EEG FM pretrained on approximately 800,000 hours of recordings from 353 datasets. To our knowledge, this constitutes the largest reported multi-domain pretraining corpus for a general-purpose EEG FM. \modelname{} combines a simple model architecture with common head-space normalization, topographic tokenization, and physical-time attention. Together, these components accommodate differences in electrode locations, channel configurations, and temporal resolution, providing a common framework for learning from heterogeneous EEG recordings and investigating scaling behavior.

We evaluate \modelname{} across 20 downstream datasets in both cross-subject and within-subject settings, demonstrating significantly improved average performance over existing EEG FMs. We further examine data scaling from 56,000 to 800,000 pretraining hours and model scaling from 18M to 108M parameters. Within these ranges, increasing either dimension improves downstream generalization. These findings provide empirical support for scaling EEG FMs through both larger heterogeneous corpora and increased model capacity.

\section{Methods}
\label{sec:methods}

\begin{figure}[t]
  \centering
  \includegraphics[width=\textwidth]{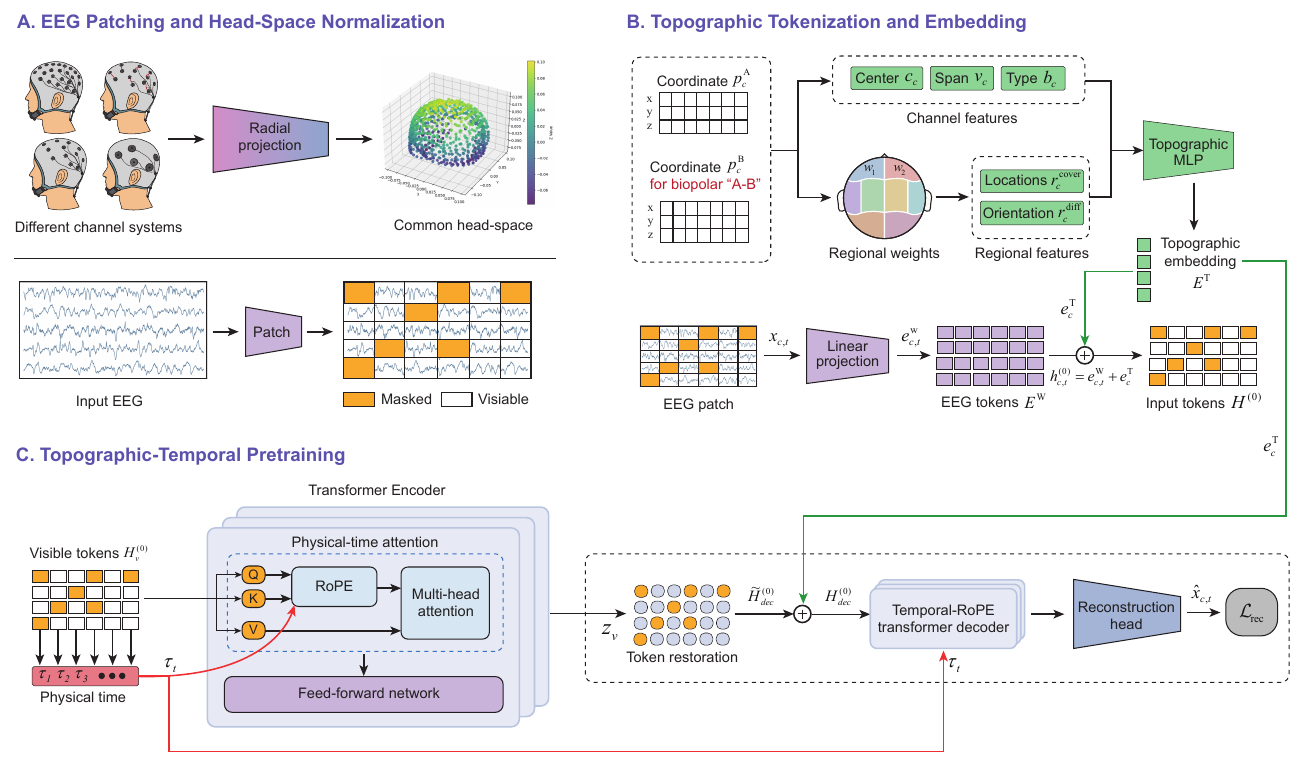}
  \caption{Overview of the \modelname{} model architecture and pretraining framework. (A) EEG patching, spatiotemporal block masking, and common head-space normalization. (B) Waveform and topographic embedding of the input patches. (C) The Transformer encoder with physical-time attention and topography-temporal guided mask reconstruction.}
  \label{fig:mindx_overview}
\end{figure}

The overall architecture of the proposed \modelname{} is presented in Figure~\ref{fig:mindx_overview}. \modelname{} targets EEG representation learning across datasets and channel systems. It combines common head-space normalization~(Figure~\ref{fig:mindx_overview}A) with topographic tokenization~(Figure~\ref{fig:mindx_overview}B) to model heterogeneous channels and their spatial relationships. Topographic-temporal masked pretraining~(Figure~\ref{fig:mindx_overview}C) then enables the model to learn general representations across channels and time.

\subsection{EEG Patching and Common Head-Space Normalization}
\label{sec:patch}

To convert continuous raw EEG signals into a discrete sequence suitable for a Transformer while removing coordinate and scale discrepancies across channel systems, we first segment the signals and then normalize channel coordinates to a common head space, as illustrated in Figure~\ref{fig:mindx_overview}A.

\paragraph{EEG Patching.}

We represent a multichannel EEG segment as $X\in\mathbb{R}^{C\times L}$, where $C$ is the number of channels and $L$ is the number of samples. We then apply a sliding window of length $P$ and stride $S$ to every channel, as shown in Figure~\ref{fig:mindx_overview}A. Each channel yields
\[
T=\left\lfloor\frac{L-P}{S}\right\rfloor+1
\]
patches. We denote the local waveform of channel $c$ at temporal position $t$ by $x_{c,t}\in\mathbb{R}^{P}$.

\paragraph{Representation of Non-bipolar and Bipolar Channels.}

To represent non-bipolar and bipolar channels within the same model, we associate channel $c$ with two endpoints $p_c^A,p_c^B\in\mathbb{R}^{3}$ and an indicator $b_c\in\{0,1\}$ specifying whether the second endpoint is valid. A non-bipolar channel is represented by a single named electrode, we therefore retain only $p_c^A$ and set $p_c^B=0$ and $b_c=0$. For a bipolar channel, the ordered endpoints $(p_c^A,p_c^B)$ are retained and $b_c=1$, with the signal direction defined as $A-B$.

\paragraph{Head-Space Normalization.}

Recordings from different datasets have different electrode systems with multiple coordinate origins and head scales. Using their raw coordinates directly may therefore cause the model to mistake system-specific differences for neurophysiological spatial differences, especially when pretraining on highly heterogeneous large-scale data. To obtain channel coordinates that are comparable across datasets and channel systems, we radially project every system into a common head-space.

As illustrated in Figure~\ref{fig:mindx_overview}, we first express all the coordinates in a right-handed head coordinate system~\cite{schalk2004physionet_mi}. For coordinate system $f$, let $\mathcal{P}_f$ denote the set of electrode coordinates. We estimate the head center $o_f$ and radius $r_f$ by least-squares sphere fitting:
\[
(o_f,r_f)=\arg\min_{o,r}\sum_{p_i\in\mathcal{P}_f}
\left(\lVert p_i-o\rVert_2-r\right)^2.
\]
For electrode $e$ in system $f$, the raw position $p_{f,e}^{\mathrm{raw}}$ is projected along the direction from the estimated head center onto a reference sphere of radius $R_0$, finally obtaining the normalized coordinate $p_{f,e}$:
\[
p_{f,e}=R_0
\frac{p_{f,e}^{\mathrm{raw}}-o_f}
{\left\lVert p_{f,e}^{\mathrm{raw}}-o_f\right\rVert_2},
\qquad R_0=0.095\,\mathrm{m}.
\]

Such transformation removes global translation and scale differences among channel systems while preserving the direction and angular relationships of electrodes relative to the head center.

\subsection{Topographic Tokenization and Embedding}

To jointly model local EEG content and the geometric properties across channels, we use independent waveform and topographic embedding branches and fuse their representations to obtain the input EEG tokens, as shown in Figure~\ref{fig:mindx_overview}B.

\paragraph{Waveform Embedding.}

For each patch $x_{c,t}\in\mathbb{R}^{P}$, the input tokens $e_{c,t}^{\mathrm W}$ are generated by a linear projection shared by all channels:
\[
e_{c,t}^{\mathrm W}=W_p x_{c,t}+b_p,
\qquad e_{c,t}^{\mathrm W}\in\mathbb{R}^{D}.
\]
where $D$ is the embedding dimension, $W_p$ and $b_p$ are learnable parameters shared across channels.

\paragraph{Topographic Embedding.}

Encoding a channel with a single electrode coordinate cannot describe the direction or endpoint separation of a bipolar channel. To retain spatial location, direction, and regional relationships for both types of channels, we define the topographic descriptor of channel $c$ as
\[
g_c=\left[c_c,\,v_c,\,b_c,\,r_c^{\mathrm{cover}},\,
r_c^{\mathrm{diff}}\right]\in\mathbb{R}^{23}.
\]
Here, $c_c,v_c\in\mathbb{R}^{3}$ denote the channel center and oriented span, respectively. The indicator $b_c\in\{0,1\}$ specifies whether the channel is bipolar. The vectors $r_c^{\mathrm{cover}},r_c^{\mathrm{diff}}\in\mathbb{R}^{8}$ encode the channel's location and orientation over eight scalp regions, respectively. For a non-bipolar channel, $r_c^{\mathrm{diff}}$ is set to zero.

Specifically, we define the channel center $c_c$ and oriented span $v_c$ as
\[
c_c=
\begin{cases}
p_c^A, & b_c=0,\\[2pt]
(p_c^A+p_c^B)/2, & b_c=1,
\end{cases}
\qquad
v_c=
\begin{cases}
0, & b_c=0,\\[2pt]
p_c^A-p_c^B, & b_c=1.
\end{cases}
\]
For a bipolar channel, its endpoints can be recovered as $p_c^A=c_c+v_c/2$ and $p_c^B=c_c-v_c/2$; for a non-bipolar channel, $c_c=p_c^A$ and $v_c=0$. Consequently, $(c_c,v_c)$ provides a compact spatial representation without discarding any of the original channel information.

We then further transform continuous electrode coordinates into predefined regional representations, enhancing the model's ability to capture spatial relationships. The vector $r_c^{\mathrm{cover}}$ represents the channel's regional location, whereas $r_c^{\mathrm{diff}}$ represents its regional orientation:
\[
r_c^{\mathrm{cover}}=
\begin{cases}
w(p_c^A), & b_c=0,\\[2pt]
\left[w(p_c^A)+w(p_c^B)\right]/2, & b_c=1,
\end{cases}
\qquad
r_c^{\mathrm{diff}}=
\begin{cases}
\mathbf{0}, & b_c=0,\\[2pt]
w(p_c^A)-w(p_c^B), & b_c=1.
\end{cases}
\]
Here, $w(p)=[w_1(p),\ldots,w_R(p)]$ denots the regional weights of electrode position $p$ over $R=8$ scalp regions. For predefined brain regions, we select F3, F4, C3, C4, T7, T8, P3, and P4 as regional anchors spanning the bilateral frontal, central, temporal, and posterior areas. 

To calculate the regional weights $w_r(p)$, for each anchor, we compute its spherical angular distance from $p$ and convert the distances into regional weights:
\[
d_r(p)=\arccos\left(
\frac{p^\top\mu_r}{\lVert p\rVert_2\lVert\mu_r\rVert_2}
\right),
\qquad
w_r(p)=\operatorname{softmax}_r\left(
-\frac{d_r(p)^2}{2\tau_{\mathrm{reg}}^2}
\right).
\]
Here, the coordinate of the $r$-th anchor is denoted by $\mu_r\in\mathbb{R}^{3}$, where $r=1,\ldots,R$. A smaller $d_r(p)$ produces a larger weight for the corresponding region, while the temperature $\tau_{\mathrm{reg}}$ controls the smoothness of the regional weights.

In conclusion, for a non-bipolar channel, $r_c^{\mathrm{cover}}$ gives the regional location of its electrode and $r_c^{\mathrm{diff}}$ is set to zero. For a bipolar channel, $r_c^{\mathrm{cover}}$ averages the endpoint assignments to locate the channel, while $r_c^{\mathrm{diff}}$ subtracts the assignment of endpoint B from that of endpoint A to encode its orientation. Positive and negative components therefore indicate regions associated more strongly with endpoints A and B, respectively.

\paragraph{Token Fusion.}

Finally, a two-layer topographic MLP maps the obtained topographic descriptor $g_c$ to the model dimension and obtains the topographic embedding $E^{\mathrm T}$. The topographic embedding $e_c^{\mathrm T}$ is shared by all temporal patches of channel $c$ and added to the corresponding waveform embedding, obtaining the final input token $h_{c,t}^{(0)}$:
\[
h_{c,t}^{(0)}=e_{c,t}^{\mathrm W}+e_c^{\mathrm T}.
\]

\subsection{Topographic-Temporal Pretraining}

With the obtained input tokens $H^{(0)}$, \modelname{} then models spatiotemporal dependencies by encoding topography and physical time of the input EEG tokens through Temporal RoPE~\cite{su2024roformer} in each attention layer, as illustrated in Figure~\ref{fig:mindx_overview}C.

\paragraph{Physical-Time Attention.}

For the $t$-th EEG patch $x_{c,t}$ obtained in Section~\ref{sec:patch}, we denote its actual start time in the original signal by $\tau_t$. Hence, the physical time of the $t$-th patch starts at sample $(t-1)S$ can be calculated as
\[
\tau_t=\frac{(t-1)S}{f_s},
\qquad t=1,\ldots,T,
\]
where $f_s$ is the sampling frequency, and $\tau_t$ is measured in seconds. 

As illustrated in Figure~\ref{fig:mindx_overview}C, physical time rotates the query and key vectors in each attention layer with the rotary frequencies
\[
\omega_j=\theta^{-2j/d_{\mathrm{rot}}},
\qquad
j=0,\ldots,\frac{d_{\mathrm{rot}}}{2}-1,
\]
where $\theta$ is the RoPE base and $d_{\mathrm{rot}}$ is the dimension of the rotary subspace. Query and key feature pairs are rotated by $\tau_t\omega_j$, making the resulting attention scores explicitly dependent on physical time differences between patches.

\paragraph{Encoder Representations.}

Let $\mathcal{V}$ denote the positions that remain visible after masking. We gather the corresponding tokens from the complete grid $H^{(0)}$ to form $H_v^{(0)}$, with their physical times denoted by $\tau_v$. 

The representations produced by the $\ell$-th Transformer layer are denoted by $H_v^{(\ell)}$, where $\ell=1,\ldots,L_e$ and $L_e$ is the number of encoder layers. The input tokens are encoded by Transformer encoder $F_{\mathrm{enc}}$ and produces the visible representations $Z_v$ as:
\[
Z_v=F_{\mathrm{enc}}\left(H_v^{(0)},\tau_v\right)
=H_v^{(L_e)},
\]

\paragraph{Topography- and Time-Guided Mask Reconstruction.}

Given the visible representations $Z_v$, we first project them into the decoder embedding space and restore the complete $C\times T$ token grid:
\[
\widetilde{H}_{\mathrm{dec}}^{(0)}
=
\operatorname{Restore}
\left(
\operatorname{Proj}_{\mathrm{dec}}(Z_v)
\right),
\]
where $\operatorname{Proj}_{\mathrm{dec}}$ is a linear projection and $\operatorname{Restore}$ places the visible tokens back into their original positions in the complete grid, filling masked positions with zeros.

The channel-specific topographic embeddings are then added to all decoder tokens:
\[
H_{\mathrm{dec}}^{(0)}
=
\widetilde{H}_{\mathrm{dec}}^{(0)}+E^{\mathrm T},
\]
where $E^{\mathrm T}$ is broadcast across the $T$ temporal positions.

The token grid $H_{\mathrm{dec}}^{(0)}$ is then processed by a Transformer decoder that applies Temporal RoPE according to the physical time $\tau_t$ in every attention layer, jointly guiding masked EEG reconstruction.

A linear reconstruction head maps the decoder outputs at masked positions to the predicted waveforms $\hat{x}_{c,t}$, and the model is optimized using the mean absolute reconstruction loss over masked positions:
\[
\mathcal{L}_{\mathrm{rec}}=
\frac{1}{|\mathcal{M}|P}
\sum_{(c,t)\in\mathcal{M}}
\left\lVert\hat{x}_{c,t}-x_{c,t}\right\rVert_1,
\]
where $\mathcal{M}\subseteq\{1,\ldots,C\}\times\{1,\ldots,T\}$ denotes the masked positions.

\paragraph{Geometric Perturbation.}

To improve robustness to coordinate-measurement errors and variations in cap placement, we add small Gaussian perturbations to valid endpoints during training:
\[
\tilde{p}_c^A=p_c^A+\varepsilon_c^A,
\qquad
\tilde{p}_c^B=p_c^B+\varepsilon_c^B,
\qquad
\varepsilon_c^A,\varepsilon_c^B
\overset{\mathrm{i.i.d.}}{\sim}
\mathcal{N}(0,\sigma_g^2I_3).
\]
Here, $\sigma_g$ is the standard deviation of the coordinate perturbation and $I_3$ is the three-dimensional identity matrix. Endpoint B is perturbed only for bipolar channels.

\section{Experiments}

In this section, we evaluate \modelname{} across a broad range of downstream EEG tasks. We first describe the pretraining corpus, downstream datasets, and experimental settings (Sections~\ref{sec:pretraining_corpus}--\ref{sec_exp_setting}). We then report downstream performance (Section~\ref{sec_exp_results}), followed by analyses of model scaling and the benefits of pretraining (Section~\ref{sec_model_scaling}). 


\begin{table}[b]
  \centering
  \small
  \caption{Model configurations of the pretrained \modelname{} variants.}
  \label{tab:mindx_model_configs}
  \setlength{\tabcolsep}{10pt}
  \renewcommand{\arraystretch}{1}
  \begin{tabular}{@{}lcccc@{}}
    \toprule
    Variants & $D$ & $H$ & $L_e$ & Params. \\
    \midrule
    \modelname{}-tiny  & 384 & 6  & 10 & 18M \\
    \modelname{}-small & 384 & 6  & 22 & 39M \\
    \modelname{}-base  & 512 & 8  & 22 & 69M \\
    \modelname{}-large & 640 & 10 & 22 & 108M \\
    \bottomrule
  \end{tabular}
\end{table}

\subsection{Pretraining Corpus}
\label{sec:pretraining_corpus}

\begin{table}[t]
  \centering
  \small
  \caption{Downstream task datasets and task configurations used in our evaluation.}
  \label{tab:downstream_datasets}
  \small
  \setlength{\tabcolsep}{5pt}
  \renewcommand{\arraystretch}{1.05}
  \begin{tabularx}{\textwidth}{@{}l>{\raggedright\arraybackslash}Xcccc@{}}
    \toprule
    \textbf{Dataset} & \textbf{Task} & \textbf{\#Subjects} & \textbf{\#Channels} & \textbf{Duration (s)} & \textbf{\#Classes} \\
    \midrule
    SEED~\cite{zheng2015seed} & Emotion recognition & 15 & 62 & 4 & 3 \\
    FACED~\cite{chen2023faced} & Emotion recognition* & 123 & 32 & 10 & 9 \\
    Large-MI~\cite{kaya2018largemi} & Individual-finger motor imagery & 8 & 21--22 & 3 & 5 \\
    Large-MI & Left/right/passive motor imagery* & 8 & 21--22 & 3 & 3 \\
    OpenBMI~\cite{lee2019openbmi} & Left/right-hand motor imagery & 54 & 62 & 4 & 2 \\
    HGD~\cite{schirrmeister2017deepconvnet} & Left/right-hand motor imagery & 9 & 128--133 & 4.5 & 2 \\
    HGD & Four-class motor imagery* & 9 & 128--133 & 4.5 & 4 \\
    PhysioNet-MI~\cite{goldberger2000physionet} & Four-class motor imagery & 109 & 64 & 4 & 4 \\
    UCDDB-Sleep~\cite{goldberger2000physionet} & Six-class sleep staging & 25 & 2 & 30 & 6 \\
    UCDDB-Sleep & Five-class sleep staging* & 25 & 2 & 30 & 5 \\
    TUSL~\cite{obeid2016tuh_eeg} & Background-slowing detection & 29 & 21 & 5 & 2 \\
    CAP-Sleep~\cite{terzano2001capsleep} & CAP detection & 95 & 5 & 14 & 2 \\
    CAP-Sleep & Six-class sleep staging* & 95 & 5 & 14 & 6 \\
    KUL-AAD~\cite{biesmans2016kulaad} & Attended-side decoding & 15 & 64 & 5 & 2 \\
    Meng2019~\cite{meng2019exploring} & Cursor-control classification & 42 & 58 & 3 & 2 \\
    HMC-Sleep~\cite{alvarez2021hmcsleep} & Sleep/wake detection & 76 & 4--8 & 30 & 2 \\
    HMC-Sleep & Wake/NREM/REM classification* & 76 & 4--8 & 30 & 3 \\
    SHU-MI~\cite{ma2022shu_mi} & Left/right-hand motor imagery & 25 & 32 & 4 & 2 \\
    EEGMat~\cite{zyma2019eegmat} & Mental-arithmetic detection & 36 & 19 & 4 & 2 \\
    BCIC-IV-2B~\cite{leeb2008bcic_iv_2b} & Left/right-hand motor imagery & 9 & 3 & 4.5 & 2 \\
    DTU-AAD~\cite{fuglsang2017dtuaad} & Gender-attention decoding & 18 & 64 & 5 & 2 \\
    DTU-AAD & Gender and attended-side decoding* & 18 & 64 & 5 & 4 \\
    BCIC-IV-2A~\cite{brunner2008bcic_iv_a} & Left/right-hand motor imagery & 9 & 22 & 2 & 2 \\
    Kaggle-INRIA~\cite{margaux2012kaggleERN} & P300-feedback classification & 16 & 56 & 1 & 2 \\
    TUEV~\cite{obeid2016tuh_eeg} & Epileptiform-event detection & 406 & 21 & 1.5 & 2 \\
    BCIC-IV-1~\cite{blankertz2007bciciv1} & Left-hand-vs-foot motor imagery & 2 & 55 & 2 & 2 \\
    \midrule
    \multicolumn{6}{@{}l}{*Configuration used only in the data scaling and ablation experiments.} \\
    \bottomrule
  \end{tabularx}
\end{table}

We constructed a large-scale, heterogeneous EEG pretraining corpus by aggregating data from OpenNeuro, TUEG~\cite{obeid2016tuh_eeg}, other commonly used publicly available EEG datasets, and one controlled-access clinical EEG dataset. All recordings were resampled to a common sampling rate of 200 Hz. The resulting corpus encompasses 353 datasets, 4,939 pretraining files, and 218,828 sessions, totaling 798,943.36 hours of EEG data. Further details on corpus composition are provided in Section~\ref{app:pretraining_corpus}, and dataset-level statistics are summarized in Table~\ref{tab:pretraining_corpus}.

\subsection{Evaluation Datasets}
\label{sec_downstream_datasets}

We evaluate \modelname{} on 26 downstream tasks drawn from 20 datasets, spanning motor imagery, sleep analysis, clinical EEG, cognitive state decoding, auditory attention decoding, event-related potentials, and emotion recognition. 

Table~\ref{tab:downstream_datasets} summarizes the datasets and task characteristics, including the number of subjects, number of EEG channels, recording duration, and number of target classes. For each EEG FM, downstream data are preprocessed according to the pipeline described in its original publication, including bandpass filtering, downsampling, and artifact removal.

\subsection{Experiment Settings} \label{sec_exp_setting}

\paragraph{Model Configurations.}
We pretrained four \modelname{} variants of increasing size: \modelname{}-tiny, \modelname{}-small, \modelname{}-base, and \modelname{}-large. We scaled model capacity by varying the number of Transformer layers $L_e$, the embedding dimension $D$, and the number of attention heads $H$. Table~\ref{tab:mindx_model_configs} summarizes the configurations of all four variants.

\paragraph{Baseline Models.} We compare \modelname{} against 4 strong supervised deep learning models and 16 publicly available EEG FMs: EEGNet~\cite{lawhern2018eegnet}, EEGConformer~\cite{song2022eegconformer}, DeepConvNet~\cite{schirrmeister2017deepconvnet}, ShallowConvNet~\cite{schirrmeister2017deepconvnet}, CSBrain~\cite{zhou2025csbrain}, CBraMod~\cite{wang2025cbramod}, LaBraM~\cite{jiang2024large}, BrainPro~\cite{ding2025brainpro}, Mendr~\cite{mendr}, REVE-base, REVE-large~\cite{el2025reve}, LUNA-base, LUNA-large, LUNA-huge~\cite{doner2025luna}, HEAR-base, HEAR-large~\cite{chen2025hear}, ST-EEGFormer-small, ST-EEGFormer-base, ST-EEGFormer-large~\cite{yang2026areeeg}, and LEAD~\cite{wang2025lead}.

\begin{table}[!t]
\centering
\caption{Summary of the cross-subject evaluation results. Best results are \captionbest{bolded}; second best results are \protect\underline{underlined}. The ``/'' entries for EEG FMs denote the pretraining data overlap with these evaluation datasets, which are excluded from comparison.}\label{tab:cs}
\vspace{3pt}
\noindent\makebox[\textwidth][c]{%
\setlength{\tabcolsep}{3.2pt}
\renewcommand{\arraystretch}{1.0}
\resizebox{\textwidth}{!}{%
\begin{tabular}{@{}lcccccccccccccccccc@{}}
\toprule
\raisebox{-1em}[0pt][0pt]{\textbf{Methods}} & \multicolumn{2}{c}{\textbf{SEED}} & \multicolumn{2}{c}{\textbf{Large-MI}} & \multicolumn{2}{c}{\textbf{OpenBMI}} & \multicolumn{2}{c}{\textbf{HGD}} & \multicolumn{2}{c}{\textbf{PhysioNet-MI}} & \multicolumn{2}{c}{\textbf{UCDDB-Sleep}} & \multicolumn{2}{c}{\textbf{TUSL}} & \multicolumn{2}{c}{\textbf{CAP-Sleep}} & \multicolumn{2}{c}{\textbf{KUL-AAD}} \\
\cmidrule(lr){2-3}\cmidrule(lr){4-5}\cmidrule(lr){6-7}\cmidrule(lr){8-9}\cmidrule(lr){10-11}\cmidrule(lr){12-13}\cmidrule(lr){14-15}\cmidrule(lr){16-17}\cmidrule(lr){18-19}
 & FFT & LP & FFT & LP & FFT & LP & FFT & LP & FFT & LP & FFT & LP & FFT & LP & FFT & LP & FFT & LP \\
\midrule
\textit{EEGNet} & 46.93\% & / & 33.41\% & / & 71.57\% & / & 75.86\% & / & 50.24\% & / & 51.16\% & / & 48.62\% & / & 63.97\% & / & 56.62\% & / \\
\textit{EEGConformer} & 53.10\% & / & 30.80\% & / & 71.23\% & / & 79.74\% & / & 49.79\% & / & 48.98\% & / & 54.62\% & / & 64.89\% & / & 57.86\% & / \\
\textit{DeepConvNet} & 46.99\% & / & 32.51\% & / & 71.23\% & / & 77.91\% & / & 47.20\% & / & 23.39\% & / & 63.42\% & / & 73.40\% & / & 51.79\% & / \\
\textit{ShallowConvNet} & 53.82\% & / & 26.88\% & / & 73.39\% & / & 66.59\% & / & 46.60\% & / & 53.43\% & / & 50.03\% & / & 67.51\% & / & 57.91\% & / \\
\midrule
\textit{CSBrain} & 48.60\% & 48.18\% & 23.62\% & 23.85\% & 64.09\% & 57.14\% & 74.35\% & 57.22\% & 54.74\% & 45.32\% & 16.96\% & 26.47\% & 65.85\% & 66.93\% & 77.22\% & 60.51\% & 59.52\% & \underline{61.60\%} \\
\textit{CBraMod} & 49.14\% & 36.11\% & 20.00\% & 20.00\% & 49.98\% & 51.82\% & 77.16\% & \cellcolor{BestCellBlue}\textbf{64.76\%} & 55.99\% & \cellcolor{BestCellBlue}\textbf{47.37\%} & 58.74\% & 56.37\% & 76.62\% & 52.61\% & 76.60\% & 69.08\% & 50.40\% & 56.10\% \\
\textit{LaBraM} & / & / & 36.76\% & 19.41\% & 72.50\% & 50.34\% & 50.00\% & 51.72\% & / & / & -- & -- & / & / & -- & -- & 50.00\% & 50.36\% \\
\textit{BrainPro} & / & / & 23.91\% & 19.36\% & / & / & / & / & / & / & 16.67\% & 16.67\% & / & / & 78.55\% & 50.00\% & 56.58\% & 52.48\% \\
\textit{Mendr} & 48.16\% & 44.76\% & 22.58\% & 21.16\% & 77.84\% & 61.91\% & 56.68\% & 53.56\% & 47.91\% & 36.07\% & 24.47\% & 38.50\% & 66.96\% & 53.39\% & 79.40\% & 55.25\% & 62.39\% & 59.91\% \\
\textit{REVE-base} & 58.20\% & 53.47\% & 36.57\% & 25.65\% & / & / & / & / & 45.02\% & 34.86\% & 62.27\% & 53.38\% & 76.90\% & \cellcolor{BestCellBlue}\textbf{77.84\%} & 78.35\% & 65.41\% & 61.31\% & 57.15\% \\
\textit{REVE-large} & 33.27\% & 40.92\% & 33.47\% & 22.86\% & / & / & / & / & 52.29\% & 34.51\% & 50.64\% & 39.03\% & 69.44\% & 55.72\% & 70.13\% & 50.34\% & 57.91\% & 51.28\% \\
\textit{LUNA-base} & 53.53\% & 46.74\% & 33.62\% & 26.02\% & 70.91\% & 61.55\% & 61.53\% & 54.63\% & 48.74\% & 37.56\% & 62.71\% & 49.08\% & 65.39\% & 58.64\% & 79.39\% & \underline{69.15\%} & 62.45\% & 54.03\% \\
\textit{LUNA-large} & 49.89\% & 49.63\% & 30.45\% & 24.16\% & 74.55\% & 63.23\% & 65.84\% & 53.34\% & 50.60\% & 38.74\% & 62.41\% & 52.35\% & 60.42\% & 59.53\% & 77.26\% & 68.99\% & 58.61\% & 57.34\% \\
\textit{LUNA-huge} & 53.52\% & 48.50\% & 20.00\% & 26.08\% & 69.23\% & 62.66\% & 50.00\% & 54.31\% & 47.95\% & 34.55\% & 62.63\% & 52.31\% & 70.10\% & 59.50\% & 77.71\% & 68.46\% & 50.00\% & 57.55\% \\
\textit{HEAR-base} & 46.98\% & 45.72\% & 31.28\% & 19.94\% & / & / & 65.84\% & 49.57\% & 53.94\% & 30.25\% & 58.98\% & 52.46\% & / & / & / & / & \underline{63.14\%} & 51.35\% \\
\textit{HEAR-large} & 51.49\% & 44.43\% & 33.33\% & 21.70\% & / & / & 74.89\% & 50.00\% & 50.57\% & 29.71\% & 61.01\% & 52.96\% & / & / & / & / & 63.13\% & 50.52\% \\
\textit{ST-EEGFormer-small} & 56.76\% & 44.95\% & / & / & 80.16\% & 49.52\% & / & / & \underline{60.14\%} & 26.61\% & -- & -- & 70.30\% & 50.00\% & -- & -- & 59.98\% & 50.59\% \\
\textit{ST-EEGFormer-base} & 54.95\% & 39.09\% & / & / & 79.32\% & 50.23\% & / & / & 53.59\% & 25.20\% & -- & -- & 53.26\% & 50.80\% & -- & -- & 57.26\% & 53.53\% \\
\textit{ST-EEGFormer-large} & 52.81\% & 35.25\% & / & / & 50.55\% & 50.09\% & / & / & 27.59\% & 26.75\% & -- & -- & 54.87\% & 53.88\% & -- & -- & 52.06\% & 46.93\% \\
\textit{LEAD} & 48.37\% & 46.67\% & 32.87\% & 19.11\% & 81.09\% & \cellcolor{BestCellBlue}\textbf{66.14\%} & 67.03\% & 57.97\% & 54.23\% & 34.75\% & -- & -- & \underline{78.24\%} & \underline{69.44\%} & -- & -- & 60.96\% & 59.47\% \\
\midrule
\textit{\color{TikTokPink}\modelname{}-tiny} & 58.76\% & 57.80\% & 32.25\% & 23.16\% & 83.89\% & 51.36\% & 75.86\% & 50.22\% & 57.57\% & 31.28\% & 63.13\% & 59.81\% & 75.34\% & 59.98\% & 76.67\% & 63.86\% & 62.70\% & 54.14\% \\
\textit{\color{TikTokPink}\modelname{}-small} & 59.60\% & \underline{59.89\%} & 38.39\% & 21.54\% & 85.02\% & 51.55\% & 82.33\% & 50.54\% & 56.89\% & 31.54\% & 61.77\% & \underline{60.06\%} & 77.72\% & 63.78\% & 80.27\% & 65.42\% & 61.83\% & 60.94\% \\
\textit{\color{TikTokPink}\modelname{}-base} & \underline{59.76\%} & 57.59\% & \underline{38.74\%} & \underline{26.41\%} & \underline{86.75\%} & \underline{64.16\%} & \underline{83.51\%} & 51.19\% & 59.37\% & 43.93\% & \cellcolor{BestCellBlue}\textbf{68.01\%} & \cellcolor{BestCellBlue}\textbf{61.33\%} & 75.44\% & 60.12\% & \cellcolor{BestCellBlue}\textbf{85.33\%} & 57.14\% & \cellcolor{BestCellBlue}\textbf{67.57\%} & 61.42\% \\
\textit{\color{TikTokPink}\modelname{}-large} & \cellcolor{BestCellBlue}\textbf{63.62\%} & \cellcolor{BestCellBlue}\textbf{60.34\%} & \cellcolor{BestCellBlue}\textbf{40.78\%} & \cellcolor{BestCellBlue}\textbf{30.88\%} & \cellcolor{BestCellBlue}\textbf{87.68\%} & 64.00\% & \cellcolor{BestCellBlue}\textbf{85.88\%} & \underline{60.13\%} & \cellcolor{BestCellBlue}\textbf{61.40\%} & \underline{46.58\%} & \underline{65.05\%} & 59.90\% & \cellcolor{BestCellBlue}\textbf{82.84\%} & 68.95\% & \underline{80.99\%} & \cellcolor{BestCellBlue}\textbf{73.56\%} & 62.09\% & \cellcolor{BestCellBlue}\textbf{62.56\%} \\
\midrule
\textit{Gain} & +5.42\% & +6.87\% & +4.02\% & +4.80\% & +6.59\% & $-$ & +6.14\% & $-$ & +1.26\% & $-$ & +5.30\% & +4.96\% & +4.60\% & $-$ & +5.93\% & +4.41\% & +4.43\% & +0.96\% \\
\bottomrule
\end{tabular}
}%
}
\par\vspace{5pt}

\noindent\makebox[\textwidth][c]{%
\setlength{\tabcolsep}{3.2pt}
\renewcommand{\arraystretch}{1.0}
\resizebox{\textwidth}{!}{%
\begin{tabular}{@{}lcccccccccccccccccc@{}}
\toprule
\raisebox{-1em}[0pt][0pt]{\textbf{Methods}} & \multicolumn{2}{c}{\textbf{Meng2019}} & \multicolumn{2}{c}{\textbf{HMC-Sleep}} & \multicolumn{2}{c}{\textbf{SHU-MI}} & \multicolumn{2}{c}{\textbf{EEGMat}} & \multicolumn{2}{c}{\textbf{BCIC-IV-2B}} & \multicolumn{2}{c}{\textbf{DTU-AAD}} & \multicolumn{2}{c}{\textbf{BCIC-IV-2A}} & \multicolumn{2}{c}{\textbf{Kaggle-INRIA}} & \multicolumn{2}{c}{\textbf{TUEV}} \\
\cmidrule(lr){2-3}\cmidrule(lr){4-5}\cmidrule(lr){6-7}\cmidrule(lr){8-9}\cmidrule(lr){10-11}\cmidrule(lr){12-13}\cmidrule(lr){14-15}\cmidrule(lr){16-17}\cmidrule(lr){18-19}
 & FFT & LP & FFT & LP & FFT & LP & FFT & LP & FFT & LP & FFT & LP & FFT & LP & FFT & LP & FFT & LP \\
\midrule
\textit{EEGNet} & 50.79\% & / & 81.54\% & / & 62.91\% & / & 50.43\% & / & 68.44\% & / & 49.97\% & / & 50.00\% & / & 66.15\% & / & 69.31\% & / \\
\textit{EEGConformer} & 47.96\% & / & 79.17\% & / & 64.05\% & / & 65.77\% & / & 69.10\% & / & 50.08\% & / & \underline{75.87\%} & / & 57.98\% & / & 89.82\% & / \\
\textit{DeepConvNet} & 48.72\% & / & 81.87\% & / & 64.06\% & / & 49.92\% & / & 68.58\% & / & 49.98\% & / & 59.72\% & / & 59.73\% & / & 50.00\% & / \\
\textit{ShallowConvNet} & 61.20\% & / & 84.19\% & / & 62.54\% & / & 69.60\% & / & 64.29\% & / & 53.98\% & / & 51.91\% & / & 48.97\% & / & 88.65\% & / \\
\midrule
\textit{CSBrain} & 55.87\% & 57.81\% & 87.31\% & 72.54\% & 63.00\% & 59.98\% & 71.73\% & \cellcolor{BestCellBlue}\textbf{72.47\%} & 66.70\% & \cellcolor{BestCellBlue}\textbf{66.37\%} & 44.83\% & \underline{55.22\%} & 59.38\% & 50.17\% & 50.78\% & 50.58\% & 83.54\% & 83.85\% \\
\textit{CBraMod} & 51.83\% & 50.79\% & 87.54\% & 59.34\% & 64.85\% & 56.63\% & \underline{81.99\%} & 50.00\% & 68.77\% & 54.67\% & 49.92\% & 49.41\% & 51.56\% & 50.00\% & 48.44\% & 50.59\% & 87.63\% & 86.40\% \\
\textit{LaBraM} & 51.07\% & 51.38\% & -- & -- & 50.00\% & 49.92\% & 63.10\% & 50.00\% & 70.00\% & 54.81\% & 50.00\% & 50.00\% & 52.95\% & 49.83\% & / & / & 89.53\% & 83.22\% \\
\textit{BrainPro} & 61.37\% & 56.77\% & 90.32\% & 68.14\% & 65.19\% & 50.70\% & 70.08\% & 50.00\% & 54.48\% & 51.23\% & 51.81\% & 50.80\% & 61.81\% & 48.96\% & 56.08\% & 49.91\% & 86.02\% & 82.05\% \\
\textit{Mendr} & 66.48\% & 59.85\% & 83.62\% & 59.50\% & 58.12\% & 50.69\% & 69.21\% & \underline{71.19\%} & 52.88\% & 52.36\% & 47.54\% & 50.00\% & \cellcolor{BestCellBlue}\textbf{82.29\%} & 51.39\% & 52.54\% & 50.00\% & 83.93\% & \underline{89.18\%} \\
\textit{REVE-base} & 70.46\% & 56.22\% & 86.66\% & 81.06\% & 71.87\% & 55.33\% & 67.33\% & 61.34\% & / & / & 48.07\% & 47.76\% & 64.76\% & 54.34\% & 65.97\% & \cellcolor{BestCellBlue}\textbf{58.41\%} & 79.24\% & 84.93\% \\
\textit{REVE-large} & 63.55\% & 53.73\% & 82.08\% & 56.21\% & 64.55\% & 53.48\% & 55.51\% & 50.00\% & / & / & 47.13\% & 50.21\% & 46.70\% & 47.22\% & \cellcolor{BestCellBlue}\textbf{68.65\%} & \underline{57.80\%} & 86.05\% & 73.99\% \\
\textit{LUNA-base} & 60.57\% & 50.45\% & 84.12\% & 83.27\% & 68.59\% & 61.14\% & 69.01\% & 54.54\% & 69.25\% & 56.32\% & 54.58\% & 50.00\% & 55.38\% & 49.65\% & 53.69\% & 50.76\% & 91.33\% & \cellcolor{BestCellBlue}\textbf{89.97\%} \\
\textit{LUNA-large} & 58.29\% & 53.21\% & 84.79\% & 82.51\% & 67.75\% & 65.99\% & 65.42\% & 62.17\% & 69.29\% & 55.71\% & 51.27\% & 52.58\% & 56.08\% & 52.08\% & 55.84\% & 52.69\% & 91.84\% & 88.57\% \\
\textit{LUNA-huge} & 54.39\% & 55.32\% & 81.87\% & 84.94\% & 50.00\% & \underline{67.07\%} & 67.80\% & 67.16\% & 68.82\% & 51.51\% & 50.79\% & 52.09\% & 52.08\% & \underline{57.81\%} & 50.00\% & 54.45\% & 91.84\% & 88.24\% \\
\textit{HEAR-base} & 60.09\% & 49.38\% & / & / & 61.24\% & 50.65\% & / & / & 67.03\% & \underline{64.01\%} & 50.82\% & \cellcolor{BestCellBlue}\textbf{55.62\%} & 52.95\% & 50.87\% & / & / & / & / \\
\textit{HEAR-large} & 60.30\% & 50.17\% & / & / & 65.14\% & 50.03\% & / & / & 68.77\% & 61.46\% & 51.69\% & 50.45\% & 52.43\% & 50.87\% & / & / & / & / \\
\textit{ST-EEGFormer-small} & 63.06\% & 49.76\% & -- & -- & 69.52\% & 49.49\% & 66.82\% & 50.00\% & / & / & 50.58\% & 50.26\% & / & / & \underline{66.44\%} & 54.95\% & \underline{93.84\%} & 88.74\% \\
\textit{ST-EEGFormer-base} & 65.10\% & 49.76\% & -- & -- & 49.51\% & 49.74\% & 69.75\% & 51.13\% & / & / & \underline{54.80\%} & 48.64\% & / & / & 48.67\% & 56.49\% & 87.55\% & 67.03\% \\
\textit{ST-EEGFormer-large} & 51.17\% & 50.28\% & -- & -- & 50.39\% & 52.70\% & 64.08\% & 48.66\% & / & / & 52.05\% & 50.00\% & / & / & 63.53\% & 57.54\% & 87.30\% & 79.53\% \\
\textit{LEAD} & 68.38\% & \underline{62.51\%} & -- & -- & 71.99\% & 60.66\% & 79.46\% & 61.50\% & 57.97\% & 53.25\% & 51.99\% & 52.19\% & 64.06\% & \cellcolor{BestCellBlue}\textbf{62.33\%} & 55.56\% & 50.57\% & \cellcolor{BestCellBlue}\textbf{94.06\%} & 84.67\% \\
\midrule
\textit{\color{TikTokPink}\modelname{}-tiny} & 68.49\% & 53.70\% & 87.74\% & 85.04\% & 69.36\% & 55.62\% & 65.19\% & 50.00\% & \underline{70.99\%} & 58.35\% & 50.87\% & 50.28\% & 65.10\% & 49.83\% & 63.61\% & 52.74\% & 83.50\% & 87.73\% \\
\textit{\color{TikTokPink}\modelname{}-small} & 69.49\% & 58.15\% & 91.38\% & 84.90\% & \cellcolor{BestCellBlue}\textbf{73.21\%} & 54.38\% & 80.71\% & 50.00\% & 68.63\% & 57.69\% & 50.77\% & 50.36\% & 72.57\% & 51.91\% & 57.22\% & 50.71\% & 79.65\% & 85.74\% \\
\textit{\color{TikTokPink}\modelname{}-base} & \underline{71.18\%} & 62.34\% & \underline{91.39\%} & \underline{86.81\%} & 70.75\% & 64.80\% & \cellcolor{BestCellBlue}\textbf{82.79\%} & 49.47\% & 70.47\% & 55.66\% & 52.49\% & 50.41\% & 74.13\% & 52.60\% & 65.56\% & 51.17\% & 90.66\% & 87.05\% \\
\textit{\color{TikTokPink}\modelname{}-large} & \cellcolor{BestCellBlue}\textbf{72.25\%} & \cellcolor{BestCellBlue}\textbf{63.89\%} & \cellcolor{BestCellBlue}\textbf{92.02\%} & \cellcolor{BestCellBlue}\textbf{88.70\%} & \underline{72.44\%} & \cellcolor{BestCellBlue}\textbf{68.02\%} & 75.48\% & 50.00\% & \cellcolor{BestCellBlue}\textbf{72.12\%} & 62.55\% & \cellcolor{BestCellBlue}\textbf{55.50\%} & 52.84\% & \underline{75.87\%} & 53.99\% & 62.16\% & 53.36\% & 84.08\% & 85.81\% \\
\midrule
\textit{Gain} & +1.79\% & +1.38\% & +1.70\% & +3.76\% & +1.22\% & +0.95\% & +0.80\% & $-$ & +2.12\% & $-$ & +0.70\% & $-$ & $-$ & $-$ & $-$ & $-$ & $-$ & $-$ \\
\bottomrule
\end{tabular}
}%
}
\par

\end{table}

\begin{table}[!t]
\centering
\caption{Summary of the within-subject evaluation results.}\label{tab:ws}
\vspace{3pt}
\noindent\makebox[\textwidth][c]{%
\setlength{\tabcolsep}{3.2pt}
\renewcommand{\arraystretch}{1.0}
\resizebox{\textwidth}{!}{%
\begin{tabular}{@{}lcccccccccccccccccc@{}}
\toprule
\raisebox{-1em}[0pt][0pt]{\textbf{Methods}} & \multicolumn{2}{c}{\textbf{HGD}} & \multicolumn{2}{c}{\textbf{BCIC-IV-2A}} & \multicolumn{2}{c}{\textbf{Large-MI}} & \multicolumn{2}{c}{\textbf{PhysioNet-MI}} & \multicolumn{2}{c}{\textbf{OpenBMI}} & \multicolumn{2}{c}{\textbf{CAP-Sleep}} & \multicolumn{2}{c}{\textbf{Meng2019}} & \multicolumn{2}{c}{\textbf{DTU-AAD}} & \multicolumn{2}{c}{\textbf{Kaggle-INRIA}} \\
\cmidrule(lr){2-3}\cmidrule(lr){4-5}\cmidrule(lr){6-7}\cmidrule(lr){8-9}\cmidrule(lr){10-11}\cmidrule(lr){12-13}\cmidrule(lr){14-15}\cmidrule(lr){16-17}\cmidrule(lr){18-19}
 & FFT & LP & FFT & LP & FFT & LP & FFT & LP & FFT & LP & FFT & LP & FFT & LP & FFT & LP & FFT & LP \\
\midrule
\textit{EEGNet} & 73.98\% & / & 50.00\% & / & 36.86\% & / & 53.65\% & / & 72.01\% & / & 66.83\% & / & 67.44\% & / & 52.54\% & / & 56.34\% & / \\
\textit{EEGConformer} & 76.93\% & / & 67.46\% & / & 38.09\% & / & 56.37\% & / & 72.92\% & / & 73.51\% & / & 72.77\% & / & 59.01\% & / & 61.04\% & / \\
\textit{DeepConvNet} & 75.42\% & / & 55.15\% & / & 36.91\% & / & 52.43\% & / & 73.50\% & / & 74.01\% & / & 69.32\% & / & 63.15\% & / & 55.57\% & / \\
\textit{ShallowConvNet} & 79.44\% & / & 53.64\% & / & 41.92\% & / & 50.76\% & / & 76.01\% & / & 71.26\% & / & 73.94\% & / & 73.79\% & / & 59.01\% & / \\
\midrule
\textit{CSBrain} & 74.91\% & 59.89\% & 64.62\% & 53.42\% & 32.03\% & 24.48\% & 61.74\% & \underline{50.75\%} & 62.90\% & 61.75\% & 75.68\% & 66.38\% & 60.77\% & 61.37\% & 51.19\% & 61.56\% & 62.55\% & 57.09\% \\
\textit{CBraMod} & 80.60\% & \underline{66.40\%} & 62.17\% & 49.80\% & 20.00\% & 20.00\% & 60.90\% & \cellcolor{BestCellBlue}\textbf{51.71\%} & 50.29\% & 49.86\% & 77.58\% & \underline{72.19\%} & 51.55\% & 54.25\% & 2.61\% & 51.79\% & 56.78\% & 51.48\% \\
\textit{LaBraM} & 57.50\% & 48.96\% & 49.26\% & 51.51\% & 37.58\% & 20.77\% & / & / & 75.05\% & 50.63\% & -- & -- & 69.90\% & 50.89\% & 54.46\% & 51.41\% & / & / \\
\textit{BrainPro} & / & / & 63.37\% & 52.75\% & 35.54\% & 19.20\% & / & / & / & / & 79.52\% & 50.00\% & 72.75\% & 62.17\% & \underline{80.24\%} & 52.46\% & 59.69\% & 49.57\% \\
\textit{Mendr} & 77.96\% & 53.24\% & 63.99\% & \cellcolor{BestCellBlue}\textbf{65.70\%} & 37.69\% & 21.15\% & 52.96\% & 37.60\% & 78.90\% & 62.25\% & 81.81\% & 54.93\% & 73.18\% & 67.73\% & 62.96\% & 50.39\% & 57.14\% & 50.15\% \\
\textit{REVE-base} & / & / & 71.78\% & 54.08\% & 51.63\% & 27.72\% & 58.62\% & 36.48\% & / & / & 80.53\% & 68.48\% & 80.66\% & 65.29\% & 78.49\% & \cellcolor{BestCellBlue}\textbf{68.10\%} & \underline{69.88\%} & \cellcolor{BestCellBlue}\textbf{60.59\%} \\
\textit{REVE-large} & / & / & 50.00\% & 49.11\% & 44.23\% & 23.32\% & 57.03\% & 33.11\% & / & / & 72.46\% & 51.10\% & 73.60\% & 55.23\% & 55.63\% & 50.96\% & 66.71\% & 52.67\% \\
\textit{LUNA-base} & 69.81\% & 55.60\% & 61.30\% & 48.74\% & 40.49\% & 28.27\% & 55.85\% & 36.31\% & 72.01\% & 61.28\% & 78.94\% & 69.42\% & 74.23\% & 64.81\% & 67.38\% & 56.76\% & 59.87\% & 52.78\% \\
\textit{LUNA-large} & 72.83\% & 54.27\% & 58.76\% & 54.86\% & 36.98\% & 27.70\% & 56.52\% & 40.64\% & 72.55\% & 64.26\% & 80.33\% & 69.55\% & 74.42\% & 69.40\% & 70.63\% & 57.46\% & 61.19\% & \underline{57.38\%} \\
\textit{LUNA-huge} & 50.00\% & 56.86\% & 50.68\% & 52.86\% & 20.00\% & \underline{30.45\%} & 52.84\% & 36.86\% & 66.59\% & 62.03\% & 79.29\% & 71.69\% & 72.93\% & 67.51\% & 50.00\% & 58.94\% & 50.00\% & 56.26\% \\
\textit{HEAR-base} & 70.97\% & 51.69\% & 54.87\% & 51.13\% & 37.65\% & 21.55\% & 59.17\% & 31.02\% & / & / & / & / & 73.21\% & 58.03\% & 60.74\% & 56.37\% & / & / \\
\textit{HEAR-large} & 73.83\% & 50.93\% & 56.30\% & 57.13\% & 41.09\% & 22.06\% & 58.20\% & 27.01\% & / & / & / & / & 72.21\% & 51.58\% & 61.42\% & 56.05\% & / & / \\
\textit{ST-EEGFormer-small} & / & / & / & / & / & / & \cellcolor{BestCellBlue}\textbf{69.43\%} & 25.80\% & 84.24\% & 51.28\% & -- & -- & 79.71\% & 51.11\% & \cellcolor{BestCellBlue}\textbf{86.29\%} & 53.15\% & 64.45\% & 49.10\% \\
\textit{ST-EEGFormer-base} & / & / & / & / & / & / & 59.21\% & 24.41\% & 80.80\% & 49.30\% & -- & -- & 74.46\% & 51.28\% & 61.17\% & 51.68\% & 52.94\% & 49.95\% \\
\textit{ST-EEGFormer-large} & / & / & / & / & / & / & 31.44\% & 26.25\% & 70.19\% & 49.54\% & -- & -- & 74.71\% & 50.45\% & 54.92\% & 53.20\% & 53.38\% & 57.07\% \\
\textit{LEAD} & 75.07\% & \cellcolor{BestCellBlue}\textbf{71.35\%} & 69.30\% & \underline{64.89\%} & 46.46\% & 24.80\% & 58.69\% & 35.38\% & 82.42\% & \cellcolor{BestCellBlue}\textbf{67.50\%} & -- & -- & 79.03\% & 67.51\% & 71.75\% & \underline{61.87\%} & 61.89\% & 49.63\% \\
\midrule
\textit{\color{TikTokPink}\modelname{}-tiny} & 88.90\% & 50.79\% & \underline{74.92\%} & 53.47\% & 43.34\% & 22.51\% & 62.57\% & 30.10\% & 84.65\% & 51.54\% & \underline{83.85\%} & 68.44\% & 79.22\% & 58.18\% & 70.16\% & 53.72\% & 68.30\% & 51.04\% \\
\textit{\color{TikTokPink}\modelname{}-small} & 90.85\% & 49.71\% & 73.07\% & 54.24\% & 48.15\% & 22.52\% & 63.94\% & 30.00\% & 84.72\% & 51.19\% & 83.80\% & 68.42\% & 81.75\% & 62.45\% & 75.28\% & 53.98\% & \cellcolor{BestCellBlue}\textbf{70.09\%} & 50.23\% \\
\textit{\color{TikTokPink}\modelname{}-base} & \underline{91.27\%} & 55.71\% & 72.04\% & 51.37\% & \underline{51.67\%} & 27.00\% & \underline{67.39\%} & 46.88\% & \underline{87.45\%} & 66.01\% & 83.59\% & 59.33\% & \cellcolor{BestCellBlue}\textbf{83.04\%} & \underline{74.17\%} & 76.39\% & 56.97\% & 67.29\% & 49.93\% \\
\textit{\color{TikTokPink}\modelname{}-large} & \cellcolor{BestCellBlue}\textbf{94.48\%} & 59.95\% & \cellcolor{BestCellBlue}\textbf{76.82\%} & 55.45\% & \cellcolor{BestCellBlue}\textbf{53.41\%} & \cellcolor{BestCellBlue}\textbf{30.91\%} & 65.72\% & 47.71\% & \cellcolor{BestCellBlue}\textbf{87.94\%} & \underline{66.50\%} & \cellcolor{BestCellBlue}\textbf{85.00\%} & \cellcolor{BestCellBlue}\textbf{73.68\%} & \underline{82.54\%} & \cellcolor{BestCellBlue}\textbf{75.11\%} & 77.70\% & 58.82\% & 69.36\% & 50.12\% \\
\midrule
\textit{Gain} & +13.88\% & $-$ & +5.04\% & $-$ & +1.78\% & +0.46\% & $-$ & $-$ & +3.70\% & $-$ & +3.19\% & +1.49\% & +2.38\% & +5.71\% & $-$ & $-$ & +0.21\% & $-$ \\
\bottomrule
\end{tabular}
}%
}
\par\vspace{5pt}

\noindent\makebox[\textwidth][c]{%
\setlength{\tabcolsep}{3.2pt}
\renewcommand{\arraystretch}{1.0}
\resizebox{\textwidth}{!}{%
\begin{tabular}{@{}lcccccccccccccccccccc@{}}
\toprule
\raisebox{-1em}[0pt][0pt]{\textbf{Methods}} & \multicolumn{2}{c}{\textbf{TUSL}} & \multicolumn{2}{c}{\textbf{UCDDB-Sleep}} & \multicolumn{2}{c}{\textbf{SHU-MI}} & \multicolumn{2}{c}{\textbf{BCIC-IV-1}} & \multicolumn{2}{c}{\textbf{EEGMat}} & \multicolumn{2}{c}{\textbf{HMC-Sleep}} & \multicolumn{2}{c}{\textbf{TUEV}} & \multicolumn{2}{c}{\textbf{BCIC-IV-2B}} & \multicolumn{2}{c}{\textbf{SEED}} & \multicolumn{2}{c}{\textbf{KUL-AAD}} \\
\cmidrule(lr){2-3}\cmidrule(lr){4-5}\cmidrule(lr){6-7}\cmidrule(lr){8-9}\cmidrule(lr){10-11}\cmidrule(lr){12-13}\cmidrule(lr){14-15}\cmidrule(lr){16-17}\cmidrule(lr){18-19}\cmidrule(lr){20-21}
 & FFT & LP & FFT & LP & FFT & LP & FFT & LP & FFT & LP & FFT & LP & FFT & LP & FFT & LP & FFT & LP & FFT & LP \\
\midrule
\textit{EEGNet} & 45.77\% & / & 53.45\% & / & 62.29\% & / & 47.50\% & / & 51.02\% & / & 85.81\% & / & 81.82\% & / & 71.18\% & / & 59.43\% & / & 62.38\% & / \\
\textit{EEGConformer} & 66.02\% & / & 51.36\% & / & 64.93\% & / & 48.75\% & / & 85.33\% & / & 86.30\% & / & 90.97\% & / & 71.04\% & / & 67.61\% & / & 79.14\% & / \\
\textit{DeepConvNet} & 63.32\% & / & 27.71\% & / & 64.03\% & / & 50.00\% & / & 60.34\% & / & 91.66\% & / & 50.00\% & / & 68.03\% & / & 59.60\% & / & 71.13\% & / \\
\textit{ShallowConvNet} & 73.00\% & / & 58.53\% & / & 76.04\% & / & 50.00\% & / & 89.80\% & / & 91.35\% & / & 96.66\% & / & 66.45\% & / & 79.92\% & / & 86.87\% & / \\
\midrule
\textit{CSBrain} & 84.93\% & 79.98\% & 60.96\% & 16.95\% & 85.30\% & \cellcolor{BestCellBlue}\textbf{79.56\%} & 57.50\% & \underline{57.50\%} & 90.46\% & 67.87\% & 91.24\% & 78.74\% & 97.58\% & 92.49\% & 72.74\% & \cellcolor{BestCellBlue}\textbf{69.49\%} & 59.87\% & 64.56\% & 73.84\% & 74.90\% \\
\textit{CBraMod} & 79.59\% & 62.10\% & 62.76\% & 60.96\% & 85.67\% & 62.31\% & 50.00\% & 52.50\% & 84.41\% & 53.85\% & 93.41\% & 57.87\% & 96.69\% & 87.36\% & 73.64\% & 57.69\% & 35.77\% & 48.88\% & 61.12\% & 52.12\% \\
\textit{LaBraM} & / & / & -- & -- & 50.00\% & 50.24\% & / & / & 69.67\% & 50.00\% & -- & -- & 95.19\% & 77.10\% & 71.91\% & 56.12\% & / & / & 50.00\% & 53.91\% \\
\textit{BrainPro} & / & / & 16.67\% & 16.67\% & 80.74\% & 51.63\% & 63.75\% & 46.25\% & 88.38\% & 50.00\% & 92.77\% & 66.93\% & 96.28\% & 77.18\% & 55.71\% & 49.79\% & / & / & 91.62\% & 58.82\% \\
\textit{Mendr} & 80.84\% & 76.00\% & 19.08\% & 46.58\% & 67.05\% & 51.39\% & 48.75\% & 55.00\% & 92.05\% & \underline{77.45\%} & 82.96\% & 70.66\% & 95.92\% & 83.81\% & 53.64\% & 52.71\% & 72.20\% & 53.54\% & 80.11\% & 69.41\% \\
\textit{REVE-Base} & 92.41\% & \cellcolor{BestCellBlue}\textbf{90.80\%} & 64.05\% & 55.90\% & 87.56\% & 70.35\% & 52.50\% & \underline{57.50\%} & 95.36\% & \cellcolor{BestCellBlue}\textbf{78.18\%} & \cellcolor{BestCellBlue}\textbf{94.35\%} & 86.60\% & 96.28\% & 88.28\% & / & / & 89.32\% & \cellcolor{BestCellBlue}\textbf{72.70\%} & 60.27\% & 74.31\% \\
\textit{REVE-Large} & 60.12\% & 57.51\% & 52.61\% & 36.35\% & 84.41\% & 54.15\% & 51.25\% & 53.75\% & 57.23\% & 50.00\% & 86.80\% & 58.25\% & 86.48\% & 76.70\% & / & / & 61.12\% & 42.94\% & 50.14\% & 51.47\% \\
\textit{LUNA-Base} & 89.93\% & 81.92\% & 64.38\% & 53.57\% & 86.25\% & 62.67\% & 57.50\% & 55.00\% & 78.16\% & 56.31\% & 91.87\% & 85.08\% & 95.97\% & 87.16\% & 70.52\% & 57.78\% & 77.80\% & 49.07\% & 85.25\% & 57.23\% \\
\textit{LUNA-Large} & 89.35\% & \underline{86.99\%} & 62.97\% & 55.06\% & 86.38\% & \underline{70.38\%} & 50.00\% & \cellcolor{BestCellBlue}\textbf{58.75\%} & 78.90\% & 69.30\% & 92.90\% & 88.90\% & 95.35\% & 92.07\% & 71.77\% & 57.77\% & 83.20\% & 57.91\% & 83.99\% & 64.88\% \\
\textit{LUNA-Huge} & 82.29\% & 85.85\% & 63.98\% & \underline{61.16\%} & 50.00\% & 69.76\% & 51.25\% & \underline{57.50\%} & 74.90\% & 73.74\% & 92.91\% & \underline{91.22\%} & 95.08\% & \underline{94.97\%} & 50.00\% & 56.73\% & 82.75\% & 60.29\% & 50.00\% & 62.69\% \\
\textit{HEAR-Base} & / & / & 60.58\% & 54.68\% & 85.50\% & 52.01\% & 60.00\% & 51.25\% & / & / & / & / & / & / & 70.82\% & 62.46\% & 77.53\% & 52.12\% & 80.55\% & 55.87\% \\
\textit{HEAR-Large} & / & / & 62.09\% & 55.83\% & 85.34\% & 51.93\% & 51.25\% & 51.25\% & / & / & / & / & / & / & 72.67\% & 62.42\% & 81.61\% & 49.83\% & 82.23\% & 52.87\% \\
\textit{ST-EEGFormer-Small} & 83.26\% & 67.66\% & -- & -- & 85.84\% & 53.06\% & 48.75\% & 50.00\% & \underline{97.25\%} & 51.28\% & -- & -- & \cellcolor{BestCellBlue}\textbf{98.27\%} & 85.06\% & / & / & \cellcolor{BestCellBlue}\textbf{94.09\%} & 46.83\% & \cellcolor{BestCellBlue}\textbf{95.79\%} & 51.44\% \\
\textit{ST-EEGFormer-Base} & 79.06\% & 50.92\% & -- & -- & 68.28\% & 50.86\% & 52.50\% & 47.50\% & 65.81\% & 53.75\% & -- & -- & 97.99\% & 66.56\% & / & / & \underline{93.25\%} & 45.52\% & \underline{93.70\%} & 53.79\% \\
\textit{ST-EEGFormer-Large} & 71.86\% & 60.93\% & -- & -- & 50.70\% & 49.52\% & 55.00\% & 50.00\% & 65.76\% & 51.88\% & -- & -- & 97.71\% & 46.37\% & / & / & 91.44\% & 40.93\% & 52.33\% & 53.20\% \\
\textit{LEAD} & 87.40\% & 69.49\% & -- & -- & 87.96\% & 64.45\% & \underline{65.00\%} & 53.75\% & 96.02\% & 69.09\% & -- & -- & 96.96\% & \cellcolor{BestCellBlue}\textbf{95.99\%} & 69.79\% & 53.05\% & 77.93\% & 59.91\% & 85.36\% & 76.31\% \\
\midrule
\textit{\color{TikTokPink}\modelname{}-tiny} & 89.07\% & 71.75\% & 65.81\% & 60.94\% & 87.26\% & 57.13\% & 60.00\% & \cellcolor{BestCellBlue}\textbf{58.75\%} & 93.69\% & 50.00\% & \underline{94.08\%} & 90.27\% & 96.87\% & 91.18\% & 71.68\% & 61.54\% & 84.49\% & 66.18\% & 85.38\% & 57.00\% \\
\textit{\color{TikTokPink}\modelname{}-small} & \cellcolor{BestCellBlue}\textbf{94.99\%} & 73.58\% & 64.79\% & 60.00\% & 88.39\% & 58.63\% & 51.25\% & \cellcolor{BestCellBlue}\textbf{58.75\%} & 97.22\% & 50.00\% & 93.28\% & 90.10\% & 97.67\% & 89.72\% & \underline{74.93\%} & 60.63\% & 87.74\% & 66.16\% & 89.19\% & 69.22\% \\
\textit{\color{TikTokPink}\modelname{}-base} & 91.49\% & 73.41\% & \cellcolor{BestCellBlue}\textbf{68.70\%} & 61.13\% & \underline{88.85\%} & 62.85\% & \cellcolor{BestCellBlue}\textbf{66.25\%} & 50.00\% & 97.23\% & 50.00\% & 93.99\% & 89.80\% & 97.86\% & 92.64\% & 74.84\% & 63.14\% & 89.07\% & 69.81\% & 89.04\% & \underline{78.42\%} \\
\textit{\color{TikTokPink}\modelname{}-large} & \underline{94.08\%} & 85.15\% & \underline{66.55\%} & \cellcolor{BestCellBlue}\textbf{61.35\%} & \cellcolor{BestCellBlue}\textbf{89.26\%} & 64.63\% & 55.00\% & 47.50\% & \cellcolor{BestCellBlue}\textbf{97.79\%} & 50.00\% & 93.61\% & \cellcolor{BestCellBlue}\textbf{91.71\%} & \underline{98.20\%} & 91.92\% & \cellcolor{BestCellBlue}\textbf{75.56\%} & \underline{67.05\%} & 90.49\% & \underline{71.84\%} & 90.11\% & \cellcolor{BestCellBlue}\textbf{78.86\%} \\
\midrule
\textit{Gain} & +2.58\% & $-$ & +4.32\% & +0.19\% & +1.30\% & $-$ & +1.25\% & $-$ & +0.54\% & $-$ & $-$ & +0.49\% & $-$ & $-$ & +1.92\% & $-$ & $-$ & $-$ & $-$ & +2.55\% \\
\bottomrule
\end{tabular}
}%
}
\par

\end{table}

\paragraph{Evaluation Protocol and Metrics.} 
We report balanced accuracy for all downstream tasks under both cross-subject and within-subject settings. To summarize overall performance, we also report the average balanced accuracy across all tasks. Following the evaluation protocols established in EEG-Arena~\cite{chen2026eegarena}, we randomly partition subjects into mutually exclusive training, validation, and test sets for cross-subject evaluation. For within-subject evaluation, we randomly partition samples from each subject into training, validation, and test sets. We evaluate each model on each task under two adaptation settings: full fine-tuning (FFT) and linear probing (LP). In FFT, we optimize all model parameters on the downstream task. In LP, we keep the pretrained encoder frozen and train only a linear classifier on the resulting representations.

\subsection{Experimental results on downstream tasks} \label{sec_exp_results}

Following the evaluation protocol described in Section \ref{sec_exp_setting}, we report the performance of \modelname{} and all baseline models on both cross-subject and within-subject settings.

\paragraph{Cross-subject comparison results.}
The cross-subject comparison results between \modelname{} and all the comparison baselines are presented in Table~\ref{tab:cs}. As shown in Table~\ref{tab:cs}, \modelname{} exhibits strong cross-subject generalization across diverse EEG paradigms, achieving the best performance in 23 of the 36 evaluation settings, including 15 out of 18 FFT settings and 8 out of 18 LP settings.

Compared with REVE-base, \modelname{}-base improves the average balanced accuracy by $5.3\%$ under FFT, while \modelname{}-large achieves a gain of $3.5\%$ under LP. The corresponding FFT and LP improvements over LEAD are $5.5\%$ and $2.8\%$, respectively, while those over CBraMod reach $10.4\%$ and $8.0\%$. Among models evaluated on all 18 datasets, \modelname{}-base achieves the highest average balanced accuracy of $71.9\%$ under FFT, surpassing LUNA-base by $8.3\%$. Under LP, \modelname{}-large achieves the highest average balanced accuracy of $61.4\%$, outperforming LUNA-huge by $3.5\%$.

Notably, the superiority of \modelname{} is not restricted to specific EEG paradigms, with substantial FFT gains observed in motor imagery (OpenBMI: $+6.6\%$; HGD: $+6.1\%$), sleep analysis (CAP-Sleep: $+5.9\%$), and emotion recognition (SEED: $+5.4\%$). More importantly, \modelname{} maintains a clear competitive advantage even when the pretrained backbone is frozen, achieving substantial LP improvements on SEED ($+6.9\%$), UCDDB-Sleep ($+5.0\%$), and Large-MI ($+4.8\%$). These results suggest that the superiority of \modelname{} stems not only from its adaptability to downstream tasks but also from the transferability of its pretrained representations to unseen subjects.

\paragraph{Within-subject comparison results.}
The within-subject comparison results are summarized in Table~\ref{tab:ws}. As shown in Table~\ref{tab:ws}, \modelname{} demonstrates strong competitiveness in within-subject evaluation, achieving the best or joint-best performance in 20 of the 38 evaluation settings, including 13 out of 19 FFT settings and 7 out of 19 LP settings.

Compared with REVE-base, \modelname{}-large improves the average balanced accuracy by $3.9\%$ under FFT. The corresponding FFT and LP improvements over LEAD are $5.5\%$ and $1.0\%$, respectively, while those over CBraMod reach $18.9\%$ and $8.7\%$. Averaged across all evaluated datasets, \modelname{}-large achieves the highest balanced accuracy of $81.2\%$ under FFT, surpassing LUNA-large by $8.7\%$. Under LP, \modelname{}-large achieves the highest average balanced accuracy of $64.7\%$, outperforming LUNA-huge by $1.1\%$.

The advantages of \modelname{} are particularly pronounced under FFT, with substantial improvements observed in motor imagery (HGD: $+13.9\%$; BCIC-IV-2A: $+5.0\%$) and sleep analysis (UCDDB-Sleep: $+4.3\%$; CAP-Sleep: $+3.2\%$). Under LP, \modelname{} remains competitive, achieving notable improvements on Meng2019 ($+5.7\%$) and KUL-AAD ($+2.6\%$). These results demonstrate that \modelname{} learns discriminative and generalizable EEG representations that transfer effectively across diverse downstream tasks and paradigms.

\subsection{Model scaling and benefits of pretraining} \label{sec_model_scaling}

\begin{figure}[h]
\centering
\small
\includegraphics[width=\textwidth]{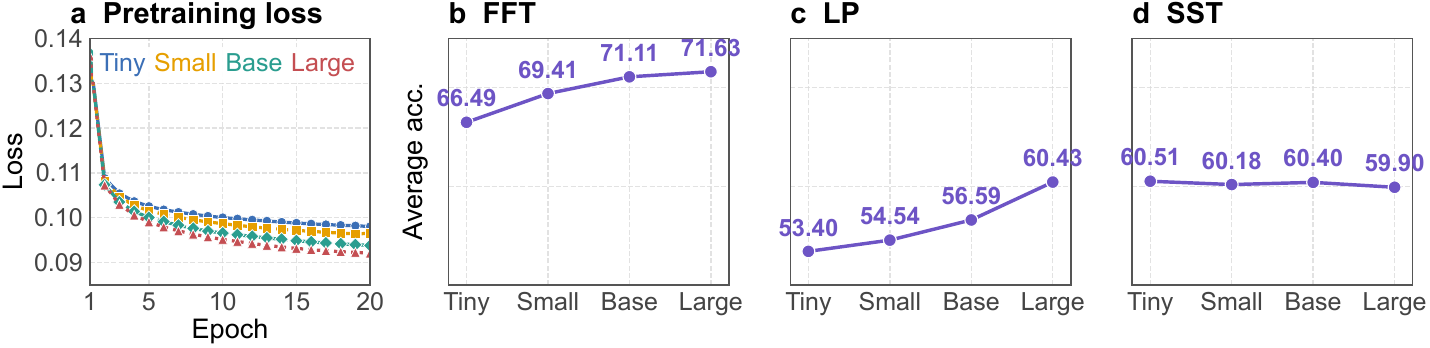}
\caption{(a) Pretraining loss for the four \modelname{} variants. (b-d) Average balanced accuracy versus model size under FFT, LP, and SST settings.}
\label{fig:model_scaling}
\end{figure}

\paragraph{Model scaling.} We further investigate how model size affects the pretraining and downstream performance of \modelname{}. Figure~\ref{fig:model_scaling} presents the pretraining loss and average balanced accuracy under FFT, LP, and architecture-matched scratch supervised training (SST) across four model scales.

As model size increases, \modelname{} consistently achieves lower pretraining loss and improved downstream performance under both FFT and LP. Notably, FFT exhibits substantial returns, increasing from $66.49\%$ to $71.63\%$, and LP shows sustained and increasingly pronounced improvements, rising from $53.40\%$ to $60.43\%$. These results suggest that larger models learn increasingly discriminative and generalizable EEG representations. Meanwhile, the diminishing gains under FFT suggest that the largest model may already have sufficient capacity to exploit the available pretraining data, and further model scaling may require a larger pretraining corpus.

In contrast, SST performance remains largely unchanged across model scales, indicating that increasing model capacity alone does not necessarily improve downstream performance. This observation highlights the importance of large-scale pretraining in unlocking the benefits of model scaling.

\paragraph{Benefits of pretraining.} We further investigate the benefits of pretraining by comparing FFT and SST under identical model architectures across different model sizes. As shown in Table~\ref{tab:pretraining}, pretraining improves downstream performance in 63 out of 64 evaluations, with average performance gains of $5.98\%$, $9.23\%$, $10.71\%$, and $11.73\%$ for the tiny, small, base, and large variants, respectively. The increasing gains across model scales indicate that larger models benefit more from pretraining, highlighting the importance of pretraining in unlocking the potential of model scaling.

\begin{table}[h]
\centering
\caption{Benefits of pretraining across model scales. The best and the second-best results are \captionbest{bolded} and \protect\underline{underlined}, respectively.}\label{tab:pretraining}
\vspace{3pt}
\small
\noindent\makebox[\textwidth][c]{%
\setlength{\tabcolsep}{2.8pt}
\renewcommand{\arraystretch}{1.0}
\scalebox{0.82}{%
\begin{tabular}{@{}lccccccccc@{}}
\toprule
\raisebox{-1em}[0pt][0pt]{\textbf{Dataset}} & \raisebox{-1em}[0pt][0pt]{\textbf{EEGNet}} & \multicolumn{2}{c}{\textbf{\modelname{}-tiny}} & \multicolumn{2}{c}{\textbf{\modelname{}-small}} & \multicolumn{2}{c}{\textbf{\modelname{}-base}} & \multicolumn{2}{c}{\textbf{\modelname{}-large}} \\
\cmidrule(lr){3-4}\cmidrule(lr){5-6}\cmidrule(lr){7-8}\cmidrule(lr){9-10}
 & & \textbf{SST} & \textbf{FFT} & \textbf{SST} & \textbf{FFT} & \textbf{SST} & \textbf{FFT} & \textbf{SST} & \textbf{FFT} \\
\midrule
SEED & 46.93\% & \underline{58.55\%} & \cellcolor{BestCellBlue}\textbf{58.76\%} (+0.21\%) & \underline{57.05\%} & \cellcolor{BestCellBlue}\textbf{59.60\%} (+2.55\%) & \underline{54.68\%} & \cellcolor{BestCellBlue}\textbf{59.76\%} (+5.08\%) & \underline{58.69\%} & \cellcolor{BestCellBlue}\textbf{63.62\%} (+4.93\%) \\
Large-MI & 33.41\% & \cellcolor{BestCellBlue}\textbf{33.67\%} & 32.25\% (-1.42\%) & 33.17\% & \cellcolor{BestCellBlue}\textbf{38.39\%} (+5.22\%) & \underline{33.86\%} & \cellcolor{BestCellBlue}\textbf{38.74\%} (+4.88\%) & 31.05\% & \cellcolor{BestCellBlue}\textbf{40.78\%} (+9.73\%) \\
OpenBMI & 71.57\% & \underline{72.07\%} & \cellcolor{BestCellBlue}\textbf{83.89\%} (+11.82\%) & \underline{76.45\%} & \cellcolor{BestCellBlue}\textbf{85.02\%} (+8.57\%) & \underline{74.80\%} & \cellcolor{BestCellBlue}\textbf{86.75\%} (+11.95\%) & \underline{73.80\%} & \cellcolor{BestCellBlue}\textbf{87.68\%} (+13.88\%) \\
HGD & 75.86\% & \underline{67.13\%} & \cellcolor{BestCellBlue}\textbf{75.86\%} (+8.73\%) & 68.86\% & \cellcolor{BestCellBlue}\textbf{82.33\%} (+13.47\%) & 67.78\% & \cellcolor{BestCellBlue}\textbf{83.51\%} (+15.73\%) & 64.98\% & \cellcolor{BestCellBlue}\textbf{85.88\%} (+20.90\%) \\
PhysioNet-MI & 50.24\% & \underline{50.97\%} & \cellcolor{BestCellBlue}\textbf{57.57\%} (+6.60\%) & \underline{52.09\%} & \cellcolor{BestCellBlue}\textbf{56.89\%} (+4.80\%) & \underline{50.94\%} & \cellcolor{BestCellBlue}\textbf{59.37\%} (+8.43\%) & \underline{50.47\%} & \cellcolor{BestCellBlue}\textbf{61.40\%} (+10.93\%) \\
UCDDB-Sleep & 51.16\% & \underline{52.39\%} & \cellcolor{BestCellBlue}\textbf{63.13\%} (+10.74\%) & \underline{52.93\%} & \cellcolor{BestCellBlue}\textbf{61.77\%} (+8.84\%) & \underline{53.06\%} & \cellcolor{BestCellBlue}\textbf{68.01\%} (+14.95\%) & \underline{52.96\%} & \cellcolor{BestCellBlue}\textbf{65.05\%} (+12.09\%) \\
TUSL & 48.62\% & \underline{62.13\%} & \cellcolor{BestCellBlue}\textbf{75.34\%} (+13.21\%) & \underline{58.31\%} & \cellcolor{BestCellBlue}\textbf{77.72\%} (+19.41\%) & \underline{62.23\%} & \cellcolor{BestCellBlue}\textbf{75.44\%} (+13.21\%) & \underline{61.02\%} & \cellcolor{BestCellBlue}\textbf{82.84\%} (+21.82\%) \\
CAP-Sleep & 63.97\% & \underline{72.12\%} & \cellcolor{BestCellBlue}\textbf{76.67\%} (+4.55\%) & \underline{68.50\%} & \cellcolor{BestCellBlue}\textbf{80.27\%} (+11.77\%) & \underline{74.49\%} & \cellcolor{BestCellBlue}\textbf{85.33\%} (+10.84\%) & \underline{69.42\%} & \cellcolor{BestCellBlue}\textbf{80.99\%} (+11.57\%) \\
KUL-AAD & 56.62\% & \underline{57.46\%} & \cellcolor{BestCellBlue}\textbf{62.70\%} (+5.24\%) & \underline{57.00\%} & \cellcolor{BestCellBlue}\textbf{61.83\%} (+4.83\%) & 55.60\% & \cellcolor{BestCellBlue}\textbf{67.57\%} (+11.97\%) & 54.70\% & \cellcolor{BestCellBlue}\textbf{62.09\%} (+7.39\%) \\
Meng2019 & 50.79\% & \underline{62.20\%} & \cellcolor{BestCellBlue}\textbf{68.49\%} (+6.29\%) & \underline{63.96\%} & \cellcolor{BestCellBlue}\textbf{69.49\%} (+5.53\%) & \underline{62.65\%} & \cellcolor{BestCellBlue}\textbf{71.18\%} (+8.53\%) & \underline{63.37\%} & \cellcolor{BestCellBlue}\textbf{72.25\%} (+8.88\%) \\
HMC-Sleep & 81.54\% & \underline{85.27\%} & \cellcolor{BestCellBlue}\textbf{87.74\%} (+2.47\%) & \underline{85.46\%} & \cellcolor{BestCellBlue}\textbf{91.38\%} (+5.92\%) & \underline{84.42\%} & \cellcolor{BestCellBlue}\textbf{91.39\%} (+6.97\%) & \underline{84.06\%} & \cellcolor{BestCellBlue}\textbf{92.02\%} (+7.96\%) \\
SHU-MI & 62.91\% & \underline{64.47\%} & \cellcolor{BestCellBlue}\textbf{69.36\%} (+4.89\%) & \underline{65.41\%} & \cellcolor{BestCellBlue}\textbf{73.21\%} (+7.80\%) & \underline{66.47\%} & \cellcolor{BestCellBlue}\textbf{70.75\%} (+4.28\%) & \underline{66.59\%} & \cellcolor{BestCellBlue}\textbf{72.44\%} (+5.85\%) \\
EEGMat & 50.43\% & \underline{60.04\%} & \cellcolor{BestCellBlue}\textbf{65.19\%} (+5.15\%) & \underline{58.34\%} & \cellcolor{BestCellBlue}\textbf{80.71\%} (+22.37\%) & \underline{61.69\%} & \cellcolor{BestCellBlue}\textbf{82.79\%} (+21.10\%) & \underline{59.24\%} & \cellcolor{BestCellBlue}\textbf{75.48\%} (+16.24\%) \\
BCIC-IV-2B & 68.44\% & \underline{69.25\%} & \cellcolor{BestCellBlue}\textbf{70.99\%} (+1.74\%) & 67.50\% & \cellcolor{BestCellBlue}\textbf{68.63\%} (+1.13\%) & 66.98\% & \cellcolor{BestCellBlue}\textbf{70.47\%} (+3.49\%) & \underline{68.73\%} & \cellcolor{BestCellBlue}\textbf{72.12\%} (+3.39\%) \\
DTU-AAD & 49.97\% & \underline{50.53\%} & \cellcolor{BestCellBlue}\textbf{50.87\%} (+0.34\%) & 49.42\% & \cellcolor{BestCellBlue}\textbf{50.77\%} (+1.35\%) & 46.80\% & \cellcolor{BestCellBlue}\textbf{52.49\%} (+5.69\%) & 49.35\% & \cellcolor{BestCellBlue}\textbf{55.50\%} (+6.15\%) \\
BCIC-IV-2A & 50.00\% & \underline{50.00\%} & \cellcolor{BestCellBlue}\textbf{65.10\%} (+15.10\%) & 48.44\% & \cellcolor{BestCellBlue}\textbf{72.57\%} (+24.13\%) & \underline{50.00\%} & \cellcolor{BestCellBlue}\textbf{74.13\%} (+24.13\%) & \underline{50.00\%} & \cellcolor{BestCellBlue}\textbf{75.87\%} (+25.87\%) \\
\midrule
\textbf{Average} & 57.03\% & \underline{60.51\%} & \cellcolor{BestCellBlue}\textbf{66.49\%} (+5.98\%) & \underline{60.18\%} & \cellcolor{BestCellBlue}\textbf{69.41\%} (+9.23\%) & \underline{60.40\%} & \cellcolor{BestCellBlue}\textbf{71.11\%} (+10.71\%) & \underline{59.90\%} & \cellcolor{BestCellBlue}\textbf{71.63\%} (+11.73\%) \\
\bottomrule
\end{tabular}
}%
}
\par
\end{table}

Moreover, even without pretraining, all four \modelname{} variants outperform EEGNet on average, suggesting that the proposed architecture itself provides an effective inductive bias for EEG modeling. Pretraining further amplifies this architectural advantage by enabling the learning of transferable representations from large-scale EEG data.


\subsection{Data scaling of pretraining} \label{sec_data_scaling}

To investigate the benefits of scaling up pretraining data, we compare two \modelname{}-tiny models pretrained on corpora of substantially different sizes. The smaller corpus contains 56.5k hours of EEG recordings and the larger corpus contains 798.9k hours of EEG recordings. We denote the corresponding models as \textit{\modelname{}-tiny-56K} and \textit{\modelname{}-tiny-800K}, respectively. The model architecture and downstream evaluation settings are kept unchanged.

\begin{table}[h]
\centering
\caption{Cross-subject FFT performance of \modelname{}-tiny-56K and \modelname{}-tiny-800K. The best result for each metric on each dataset is highlighted in bold.}
\label{tab:data_scaling}
\small
\setlength{\tabcolsep}{4pt}
\renewcommand{\arraystretch}{1.08}
\resizebox{\textwidth}{!}{%
\begin{tabular}{@{}llcccccc@{}}
\toprule
\raisebox{-1em}[0pt][0pt]{\textbf{Dataset}}
& \raisebox{-1em}[0pt][0pt]{\textbf{Task}}
& \multicolumn{3}{c}{\textbf{\modelname{}-tiny-56K}}
& \multicolumn{3}{c}{\textbf{\modelname{}-tiny-800K}} \\
\cmidrule(lr){3-5}\cmidrule(lr){6-8}
& & B-ACC & Weighted-F1 & Macro-F1
& B-ACC & Weighted-F1 & Macro-F1 \\
\midrule
EEGMat       & Mental-arithmetic detection       & \cellcolor{BestCellBlue}\textbf{71.94\%} & \cellcolor{BestCellBlue}\textbf{80.98\%} & \cellcolor{BestCellBlue}\textbf{73.45\%} & 65.19\% ($\downarrow$6.75) & 75.21\% ($\downarrow$5.77) & 65.82\% ($\downarrow$7.63) \\
Large-MI     & Left/right/passive motor imagery  & 63.79\% & 63.56\% & 63.58\% & \cellcolor{BestCellBlue}\textbf{69.48\%} ($\uparrow$5.69) & \cellcolor{BestCellBlue}\textbf{69.51\%} ($\uparrow$5.95) & \cellcolor{BestCellBlue}\textbf{69.50\%} ($\uparrow$5.92) \\
PhysioNet-MI & Four-class motor imagery          & 51.80\% & 51.71\% & 51.70\% & \cellcolor{BestCellBlue}\textbf{57.57\%} ($\uparrow$5.77) & \cellcolor{BestCellBlue}\textbf{57.71\%} ($\uparrow$6.00) & \cellcolor{BestCellBlue}\textbf{57.71\%} ($\uparrow$6.01) \\
TUEV         & Epileptiform-event detection      & 78.86\% & 95.25\% & 73.23\% & \cellcolor{BestCellBlue}\textbf{83.50\%} ($\uparrow$4.64) & \cellcolor{BestCellBlue}\textbf{96.74\%} ($\uparrow$1.49) & \cellcolor{BestCellBlue}\textbf{80.41\%} ($\uparrow$7.18) \\
HGD          & Four-class motor imagery          & 74.06\% & 73.78\% & 73.79\% & \cellcolor{BestCellBlue}\textbf{81.67\%} ($\uparrow$7.61) & \cellcolor{BestCellBlue}\textbf{81.75\%} ($\uparrow$7.97) & \cellcolor{BestCellBlue}\textbf{81.75\%} ($\uparrow$7.96) \\
FACED        & Emotion recognition               & 15.62\% & 15.70\% & 15.51\% & \cellcolor{BestCellBlue}\textbf{32.04\%} ($\uparrow$16.42) & \cellcolor{BestCellBlue}\textbf{30.68\%} ($\uparrow$14.98) & \cellcolor{BestCellBlue}\textbf{31.04\%} ($\uparrow$15.53) \\
CAP-Sleep    & Six-class sleep staging           & 62.02\% & 70.97\% & 61.87\% & \cellcolor{BestCellBlue}\textbf{64.13\%} ($\uparrow$2.11) & \cellcolor{BestCellBlue}\textbf{73.79\%} ($\uparrow$2.82) & \cellcolor{BestCellBlue}\textbf{64.32\%} ($\uparrow$2.45) \\
HMC-Sleep    & Wake/NREM/REM classification      & 75.89\% & 82.08\% & 76.03\% & \cellcolor{BestCellBlue}\textbf{81.26\%} ($\uparrow$5.37) & \cellcolor{BestCellBlue}\textbf{85.31\%} ($\uparrow$3.23) & \cellcolor{BestCellBlue}\textbf{81.28\%} ($\uparrow$5.25) \\
DTU-AAD      & Gender-attention decoding         & \cellcolor{BestCellBlue}\textbf{50.91\%} & 49.74\% & 44.84\% & 50.87\% ($\downarrow$0.04) & \cellcolor{BestCellBlue}\textbf{50.75\%} ($\uparrow$1.01) & \cellcolor{BestCellBlue}\textbf{46.34\%} ($\uparrow$1.50) \\
KUL-AAD      & Attended-side decoding            & 62.00\% & \cellcolor{BestCellBlue}\textbf{61.04\%} & \cellcolor{BestCellBlue}\textbf{61.03\%} & \cellcolor{BestCellBlue}\textbf{62.70\%} ($\uparrow$0.70) & 60.46\% ($\downarrow$0.58) & 60.45\% ($\downarrow$0.58) \\
UCDDB-Sleep  & Five-class sleep staging          & 70.68\% & 72.38\% & 70.73\% & \cellcolor{BestCellBlue}\textbf{71.58\%} ($\uparrow$0.90) & \cellcolor{BestCellBlue}\textbf{75.30\%} ($\uparrow$2.92) & \cellcolor{BestCellBlue}\textbf{73.44\%} ($\uparrow$2.71) \\
OpenBMI      & Left/right-hand motor imagery     & 81.09\% & 81.00\% & 81.00\% & \cellcolor{BestCellBlue}\textbf{83.89\%} ($\uparrow$2.80) & \cellcolor{BestCellBlue}\textbf{83.83\%} ($\uparrow$2.83) & \cellcolor{BestCellBlue}\textbf{83.83\%} ($\uparrow$2.83) \\
BCIC-IV-2B   & Left/right-hand motor imagery     & 66.98\% & 66.93\% & 66.93\% & \cellcolor{BestCellBlue}\textbf{70.99\%} ($\uparrow$4.01) & \cellcolor{BestCellBlue}\textbf{70.98\%} ($\uparrow$4.05) & \cellcolor{BestCellBlue}\textbf{70.98\%} ($\uparrow$4.05) \\
SHU-MI       & Left/right-hand motor imagery     & 66.24\% & 65.76\% & 65.79\% & \cellcolor{BestCellBlue}\textbf{69.36\%} ($\uparrow$3.12) & \cellcolor{BestCellBlue}\textbf{69.14\%} ($\uparrow$3.38) & \cellcolor{BestCellBlue}\textbf{69.16\%} ($\uparrow$3.37) \\
SEED         & Emotion recognition               & 57.99\% & 57.42\% & 57.14\% & \cellcolor{BestCellBlue}\textbf{58.76\%} ($\uparrow$0.77) & \cellcolor{BestCellBlue}\textbf{58.60\%} ($\uparrow$1.18) & \cellcolor{BestCellBlue}\textbf{58.31\%} ($\uparrow$1.17) \\
DTU-AAD      & Gender and attended-side decoding & 24.64\% & 22.87\% & 21.26\% & \cellcolor{BestCellBlue}\textbf{27.59\%} ($\uparrow$2.95) & \cellcolor{BestCellBlue}\textbf{27.01\%} ($\uparrow$4.14) & \cellcolor{BestCellBlue}\textbf{26.91\%} ($\uparrow$5.65) \\
\midrule
\textbf{Average} & & 60.91\% & 63.20\% & 59.87\% & \cellcolor{BestCellBlue}\textbf{64.41\%} ($\uparrow$3.50) & \cellcolor{BestCellBlue}\textbf{66.67\%} ($\uparrow$3.47) & \cellcolor{BestCellBlue}\textbf{63.83\%} ($\uparrow$3.96) \\
\bottomrule
\end{tabular}
}%
\end{table}

As shown in Table~\ref{tab:data_scaling}, expanding the pretraining corpus by approximately 14 times improves performance in 42 out of 48 evaluations, yielding average gains of $3.50\%$, $3.47\%$, and $3.96\%$ in B-ACC, Weighted-F1, and Macro-F1, respectively. Particularly large improvements in B-ACC are observed in emotion recognition (FACED: $+16.42\%$), motor imagery (HGD: $+7.61\%$; PhysioNet-MI: $+5.77\%$), and sleep staging (HMC-Sleep: $+5.37\%$). Notably, consistent improvements are observed across all three metrics for every motor imagery and sleep staging task.

These results suggest that expanding the pretraining corpus enables \modelname{} to learn more generalizable EEG representations without increasing model capacity, highlighting the potential of further data scaling for EEG FMs.

\subsection{Ablation study} \label{sec_ablation}

To investigate the individual contributions of topographic embedding and physical-time attention, we independently pretrain three variants of \textit{\modelname{}-tiny-56K} under identical training settings: the full model, a variant without topographic embedding, and a variant without physical-time attention. Table~\ref{tab:ablation} presents their downstream performance across eight representative tasks.

\begin{table}[h]
\centering
\caption{Ablation results on representative downstream tasks. The best results are highlighted in bold.}
\label{tab:ablation}
\small
\setlength{\tabcolsep}{4pt}
\renewcommand{\arraystretch}{1.08}
\resizebox{\textwidth}{!}{%
\begin{tabular}{@{}lccccccccc@{}}
\toprule
\raisebox{-1em}[0pt][0pt]{\textbf{Dataset}}
& \multicolumn{3}{c}{\textbf{\modelname{}-tiny-56K (Full)}}
& \multicolumn{3}{c}{\textbf{w/o Topographic embedding}}
& \multicolumn{3}{c}{\textbf{w/o Physical-time attention}} \\
\cmidrule(lr){2-4}\cmidrule(lr){5-7}\cmidrule(lr){8-10}
& B-ACC & Weighted-F1 & Macro-F1
& B-ACC & Weighted-F1 & Macro-F1
& B-ACC & Weighted-F1 & Macro-F1 \\
\midrule
EEGMat    & \cellcolor{BestCellBlue}\textbf{71.94\%} & \cellcolor{BestCellBlue}\textbf{80.98\%} & \cellcolor{BestCellBlue}\textbf{73.45\%} & 69.98\% ($\downarrow$1.96) & 74.45\% ($\downarrow$6.53) & 67.51\% ($\downarrow$5.94) & 66.28\% ($\downarrow$5.66) & 72.69\% ($\downarrow$8.29) & 64.75\% ($\downarrow$8.70) \\
Large-MI  & \cellcolor{BestCellBlue}\textbf{63.79\%} & \cellcolor{BestCellBlue}\textbf{63.56\%} & \cellcolor{BestCellBlue}\textbf{63.58\%} & 48.65\% ($\downarrow$15.14) & 48.90\% ($\downarrow$14.66) & 49.01\% ($\downarrow$14.57) & 62.91\% ($\downarrow$0.88) & 62.89\% ($\downarrow$0.67) & 62.89\% ($\downarrow$0.69) \\
CAP-Sleep & \cellcolor{BestCellBlue}\textbf{62.02\%} & 70.97\% & 61.87\% & 61.85\% ($\downarrow$0.17) & \cellcolor{BestCellBlue}\textbf{72.47\%} ($\uparrow$1.50) & \cellcolor{BestCellBlue}\textbf{63.25\%} ($\uparrow$1.38) & 61.86\% ($\downarrow$0.16) & 72.11\% ($\uparrow$1.14) & 62.40\% ($\uparrow$0.53) \\
HMC-Sleep & \cellcolor{BestCellBlue}\textbf{75.89\%} & \cellcolor{BestCellBlue}\textbf{82.08\%} & \cellcolor{BestCellBlue}\textbf{76.03\%} & 73.84\% ($\downarrow$2.05) & 79.85\% ($\downarrow$2.23) & 73.63\% ($\downarrow$2.40) & 74.73\% ($\downarrow$1.16) & 78.94\% ($\downarrow$3.14) & 72.87\% ($\downarrow$3.16) \\
DTU-AAD   & \cellcolor{BestCellBlue}\textbf{50.91\%} & 49.74\% & 44.84\% & 50.48\% ($\downarrow$0.43) & \cellcolor{BestCellBlue}\textbf{51.50\%} ($\uparrow$1.76) & \cellcolor{BestCellBlue}\textbf{50.34\%} ($\uparrow$5.50) & 49.02\% ($\downarrow$1.89) & 51.05\% ($\uparrow$1.31) & 48.75\% ($\uparrow$3.91) \\
KUL-AAD   & \cellcolor{BestCellBlue}\textbf{62.00\%} & \cellcolor{BestCellBlue}\textbf{61.04\%} & \cellcolor{BestCellBlue}\textbf{61.03\%} & 51.85\% ($\downarrow$10.15) & 51.85\% ($\downarrow$9.19) & 51.85\% ($\downarrow$9.18) & 57.54\% ($\downarrow$4.46) & 57.45\% ($\downarrow$3.59) & 57.44\% ($\downarrow$3.59) \\
OpenBMI   & \cellcolor{BestCellBlue}\textbf{81.09\%} & \cellcolor{BestCellBlue}\textbf{81.00\%} & \cellcolor{BestCellBlue}\textbf{81.00\%} & 50.05\% ($\downarrow$31.04) & 49.95\% ($\downarrow$31.05) & 49.95\% ($\downarrow$31.05) & 78.70\% ($\downarrow$2.39) & 78.70\% ($\downarrow$2.30) & 78.70\% ($\downarrow$2.30) \\
SEED      & \cellcolor{BestCellBlue}\textbf{57.99\%} & \cellcolor{BestCellBlue}\textbf{57.42\%} & \cellcolor{BestCellBlue}\textbf{57.14\%} & 52.80\% ($\downarrow$5.19) & 52.97\% ($\downarrow$4.45) & 52.76\% ($\downarrow$4.38) & 55.59\% ($\downarrow$2.40) & 55.61\% ($\downarrow$1.81) & 55.36\% ($\downarrow$1.78) \\
\bottomrule
\end{tabular}
}%
\end{table}

Removing topographic embedding consistently degrades balanced accuracy (B-ACC) across all eight tasks, resulting in an average performance drop of $8.27\%$. Particularly pronounced degradation is observed on OpenBMI ($-31.04\%$), Large-MI ($-15.14\%$), and KUL-AAD ($-10.15\%$), highlighting the importance of explicitly modeling spatial electrode relationships for EEG representation learning.

Removing physical-time attention also consistently reduces B-ACC across all eight tasks, with an average performance drop of $2.38\%$. The largest degradation is observed on EEGMat ($-5.66\%$) and KUL-AAD ($-4.46\%$), suggesting the importance of incorporating physical-time information into temporal EEG modeling.

In conclusion, these results demonstrate that both spatial and temporal modeling contribute to the learning of discriminative and generalizable EEG representations, validating the effectiveness of each proposed component in \modelname.

\section{Conclusion and Future Work}

In this paper, we present \modelname{}, a large-scale EEG foundation model pretrained on approximately 800,000 hours of EEG recordings from 353 heterogeneous datasets. Extensive evaluations demonstrate that \modelname{} achieves state-of-the-art performance across diverse EEG paradigms under both cross-subject and within-subject settings. Our scaling experiments reveal that larger models benefit more from pretraining and learn increasingly discriminative representations, while expanding the pretraining corpus further improves downstream generalization without increasing model capacity. Ablation studies further validate the effectiveness of the proposed topographic embedding and physical-time attention mechanisms. Together, these findings highlight the importance of large-scale pretraining, model capacity, and explicit spatiotemporal modeling in learning generalizable EEG representations.

Despite these promising results, several directions remain open for future investigation. First, computational constraints limit our exploration of larger model scales, motivating further investigation into the potential of scaling EEG foundation models. Second, although our results demonstrate the benefits of expanding the pretraining corpus, a systematic investigation of how data volume, data composition, and model capacity jointly influence downstream performance remains an important open question. Future work will explore these scaling behaviors at substantially larger model and data scales. 

\section{Pretraining Corpus of \modelname{}}
\label{app:pretraining_corpus}

Table~\ref{tab:pretraining_compute} summarizes the pretraining and downstream compute of the \modelname{} model variants. All models are pretrained using NVIDIA H20 GPUs with 96 GB of HBM3 memory and a batch size of 850.

\begin{table}[htbp]
  \centering
  \small
  \caption{Pretraining and downstream compute of the \modelname{} model.}
  \label{tab:pretraining_compute}
  \begin{tabular}{lrrrrr}
    \toprule
    \raisebox{-1em}[0pt][0pt]{\textbf{Model}} & \raisebox{-1em}[0pt][0pt]{\textbf{Params.}} & \raisebox{-1em}[0pt][0pt]{\textbf{Data Hours}} & \raisebox{-1em}[0pt][0pt]{\textbf{Batch Size}} & \multicolumn{2}{c}{\textbf{H20 GPU Hours}} \\
    \cmidrule(lr){5-6}
    & & & & \textbf{Pretraining} & \textbf{Downstream} \\
    \midrule
    \textit{\modelname{}-tiny-56K} & 18M  & 56,524.6  & 850 & 249   & 3.25 \\
    \textit{\modelname{}-tiny}     & 18M  & 798,943.36 & 850 & 4,023 & 44.31 \\
    \textit{\modelname{}-small}    & 39M  & 798,943.36 & 850 & 3,761 & 94.56 \\
    \textit{\modelname{}-base}     & 69M  & 798,943.36 & 850 & 4,794 & 130.64 \\
    \textit{\modelname{}-large}    & 108M & 798,943.36 & 850 & 8,143 & 196.81 \\
    \bottomrule
  \end{tabular}
\end{table}

The datasets used for pretraining \modelname{} are summarized in Table~\ref{tab:pretraining_corpus}. The pretraining corpus consists of 4,939 recordings from 70,961 subjects and 218,828 sessions, totaling 798,943.36 hours of EEG data. The diversity and scale of the pretraining corpus contribute to the generalization capabilities of the \modelname{} model across various downstream EEG tasks.

\begingroup
\small
\setlength{\tabcolsep}{3pt}
\renewcommand{\arraystretch}{1.02}
\begin{longtable}{@{}llrrrcr@{}}
  \caption{Details of the \modelname{} pretraining corpus.}
  \label{tab:pretraining_corpus} \\
  \toprule
  \textbf{Dataset} & \textbf{Source} & \textbf{\# Pretraining Files} & \textbf{\# Subjects} & \textbf{\# Sessions} & \textbf{\# Channels} & \textbf{Duration (hours)} \\
  \midrule
  \endfirsthead
  \toprule
  \textbf{Dataset} & \textbf{Source} & \textbf{\# Pretraining Files} & \textbf{\# Subjects} & \textbf{\# Sessions} & \textbf{\# Channels} & \textbf{Duration (hours)} \\
  \midrule
  \endhead
  \midrule
  \multicolumn{7}{r}{\textit{Continued on next page}} \\
  \endfoot
  \bottomrule
  \endlastfoot
\textbf{Total} & -- & 4,939 & 70,961 & 218,828 & -- & 798,943.36 \\
\midrule
\texttt{ds001784}~\cite{ds001784:1.1.2} & OpenNeuro & 1 & 9 & 26 & 60 & 3.80 \\
\texttt{ds001785}~\cite{ds001785:1.1.1} & OpenNeuro & 1 & 18 & 53 & 63 & 24.43 \\
\texttt{ds001787}~\cite{ds001787:1.1.1} & OpenNeuro & 1 & 24 & 40 & 2 & 27.61 \\
\texttt{ds001810}~\cite{ds001810:1.1.0} & OpenNeuro & 5 & 47 & 263 & 64 & 91.20 \\
\texttt{ds001849}~\cite{ds001849:1.0.2} & OpenNeuro & 1 & 20 & 120 & 30 & 20.74 \\
\texttt{ds001971}~\cite{ds001971:1.1.1} & OpenNeuro & 1 & 20 & 273 & 108 & 39.85 \\
\texttt{ds002034}~\cite{ds002034:1.0.3} & OpenNeuro & 1 & 14 & 167 & 62 & 35.85 \\
\texttt{ds002094}~\cite{ds002094} & OpenNeuro & 1 & 20 & 43 & 30 & 19.60 \\
\texttt{ds002158}~\cite{ds002158:1.0.2} & OpenNeuro & 1 & 20 & 119 & 63 & 17.08 \\
\texttt{ds002336}~\cite{ds002336:2.0.2} & OpenNeuro & 1 & 10 & 53 & 63 & 5.70 \\
\texttt{ds002338}~\cite{ds002338:2.0.2} & OpenNeuro & 1 & 17 & 85 & 63 & 8.38 \\
\texttt{ds002691}~\cite{ds002691:1.1.0} & OpenNeuro & 1 & 20 & 20 & 32 & 6.72 \\
\texttt{ds002718}~\cite{ds002718:1.1.0} & OpenNeuro & 1 & 18 & 18 & 70 & 14.84 \\
\texttt{ds002720}~\cite{ds002720:1.0.1} & OpenNeuro & 1 & 18 & 165 & 19 & 18.73 \\
\texttt{ds002721}~\cite{ds002721:1.0.3} & OpenNeuro & 1 & 31 & 185 & 19 & 26.28 \\
\texttt{ds002722}~\cite{ds002722:1.0.1} & OpenNeuro & 1 & 19 & 94 & 32 & 22.89 \\
\texttt{ds002723}~\cite{ds002723:1.1.0} & OpenNeuro & 1 & 8 & 44 & 32 & 10.47 \\
\texttt{ds002724}~\cite{ds002724:1.0.1} & OpenNeuro & 1 & 10 & 96 & 32 & 28.61 \\
\texttt{ds002725}~\cite{ds002725:1.0.0} & OpenNeuro & 1 & 21 & 105 & 31 & 22.54 \\
\texttt{ds002778}~\cite{ds002778:1.0.5} & OpenNeuro & 1 & 31 & 46 & 32 & 2.52 \\
\texttt{ds002814}~\cite{ds002814:1.3.0} & OpenNeuro & 1 & 21 & 168 & 63 & 19.10 \\
\texttt{ds003004}~\cite{ds003004:1.1.1} & OpenNeuro & 33 & 33 & 33 & 134--229 & 47.54 \\
\texttt{ds003039}~\cite{ds003039:1.0.2} & OpenNeuro & 1 & 18 & 18 & 64 & 16.52 \\
\texttt{ds003061}~\cite{ds003061:1.1.2} & OpenNeuro & 9 & 13 & 39 & 64 & 8.02 \\
\texttt{ds003194}~\cite{ds003194:1.0.4} & OpenNeuro & 1 & 15 & 29 & 19 & 7.15 \\
\texttt{ds003195}~\cite{ds003195:1.0.4} & OpenNeuro & 1 & 10 & 20 & 19 & 4.63 \\
\texttt{ds003458}~\cite{ds003458:1.1.0} & OpenNeuro & 6 & 23 & 23 & 63 & 10.45 \\
\texttt{ds003474}~\cite{ds003474:1.1.0} & OpenNeuro & 6 & 122 & 122 & 62 & 36.61 \\
\texttt{ds003478}~\cite{ds003478:1.1.0} & OpenNeuro & 6 & 122 & 243 & 62 & 23.36 \\
\texttt{ds003490}~\cite{ds003490:1.1.0} & OpenNeuro & 6 & 50 & 75 & 63 & 12.76 \\
\texttt{ds003506}~\cite{ds003506:1.1.0} & OpenNeuro & 6 & 56 & 84 & 63 & 35.38 \\
\texttt{ds003509}~\cite{ds003509:1.1.0} & OpenNeuro & 6 & 56 & 84 & 63 & 48.53 \\
\texttt{ds003516}~\cite{ds003516:1.1.3} & OpenNeuro & 1 & 25 & 25 & 39 & 22.57 \\
\texttt{ds003517}~\cite{ds003517:1.1.0} & OpenNeuro & 6 & 17 & 34 & 63 & 13.01 \\
\texttt{ds003518}~\cite{ds003518:1.1.0} & OpenNeuro & 6 & 110 & 137 & 63 & 89.89 \\
\texttt{ds003519}~\cite{ds003519:1.1.0} & OpenNeuro & 6 & 27 & 54 & 63 & 20.50 \\
\texttt{ds003522}~\cite{ds003522:1.1.0} & OpenNeuro & 7 & 96 & 196 & 62--63 & 56.63 \\
\texttt{ds003523}~\cite{ds003523:1.1.0} & OpenNeuro & 8 & 91 & 219 & 62--63 & 84.17 \\
\texttt{ds003555}~\cite{ds003555:1.0.1} & OpenNeuro & 1 & 29 & 29 & 21 & 86.01 \\
\texttt{ds003570}~\cite{ds003570:1.0.0} & OpenNeuro & 9 & 28 & 28 & 64 & 18.34 \\
\texttt{ds003574}~\cite{ds003574:1.0.2} & OpenNeuro & 1 & 17 & 17 & 64 & 24.95 \\
\texttt{ds003620}~\cite{ds003620:1.1.1} & OpenNeuro & 2 & 42 & 42 & 32 & 46.16 \\
\texttt{ds003626}~\cite{ds003626:2.1.2} & OpenNeuro & 1 & 10 & 30 & 8 & 12.95 \\
\texttt{ds003638}~\cite{ds003638:1.0.0} & OpenNeuro & 9 & 57 & 57 & 64 & 40.60 \\
\texttt{ds003655}~\cite{ds003655:1.0.2} & OpenNeuro & 1 & 156 & 156 & 19 & 130.92 \\
\texttt{ds003670}~\cite{ds003670:1.1.0} & OpenNeuro & 1 & 25 & 62 & 32 & 72.77 \\
\texttt{ds003690}~\cite{ds003690:1.0.0} & OpenNeuro & 1 & 75 & 375 & 59 & 47.66 \\
\texttt{ds003702}~\cite{ds003702:1.0.2} & OpenNeuro & 1 & 47 & 47 & 63 & 40.46 \\
\texttt{ds003710}~\cite{ds003710:1.0.2} & OpenNeuro & 1 & 13 & 48 & 32 & 9.17 \\
\texttt{ds003739}~\cite{ds003739:1.0.3} & OpenNeuro & 50 & 30 & 120 & 128 & 20.57 \\
\texttt{ds003753}~\cite{ds003753:1.1.0} & OpenNeuro & 7 & 25 & 25 & 59--63 & 10.10 \\
\texttt{ds003768}~\cite{ds003768:1.0.13} & OpenNeuro & 1 & 33 & 254 & 30 & 60.60 \\
\texttt{ds003775}~\cite{ds003775:1.2.1} & OpenNeuro & 5 & 110 & 152 & 64 & 10.13 \\
\texttt{ds003800}~\cite{ds003800:1.0.0} & OpenNeuro & 1 & 13 & 24 & 19 & 1.41 \\
\texttt{ds003801}~\cite{ds003801:1.0.0} & OpenNeuro & 1 & 20 & 20 & 24 & 13.69 \\
\texttt{ds003810}~\cite{ds003810:2.0.2} & OpenNeuro & 1 & 10 & 50 & 15 & 5.19 \\
\texttt{ds003822}~\cite{ds003822:1.1.0} & OpenNeuro & 6 & 25 & 25 & 63 & 12.88 \\
\texttt{ds003825}~\cite{ds003825:1.2.0} & OpenNeuro & 4 & 50 & 50 & 63--127 & 46.32 \\
\texttt{ds003846}~\cite{ds003846:2.0.2} & OpenNeuro & 1 & 19 & 50 & 63 & 22.73 \\
\texttt{ds003885}~\cite{ds003885:1.0.8} & OpenNeuro & 4 & 24 & 24 & 127 & 27.06 \\
\texttt{ds003887}~\cite{ds003887:1.2.3} & OpenNeuro & 4 & 24 & 24 & 127 & 26.82 \\
\texttt{ds003944}~\cite{ds003944:1.0.1} & OpenNeuro & 1 & 82 & 82 & 61 & 7.00 \\
\texttt{ds003947}~\cite{ds003947:1.0.1} & OpenNeuro & 1 & 61 & 61 & 61 & 5.27 \\
\texttt{ds003969}~\cite{ds003969:1.0.0} & OpenNeuro & 9 & 98 & 392 & 64 & 66.53 \\
\texttt{ds003987}~\cite{ds003987:1.0.0} & OpenNeuro & 9 & 23 & 69 & 64 & 52.08 \\
\texttt{ds004000}~\cite{ds004000:1.0.0} & OpenNeuro & 1 & 43 & 86 & 128 & 12.34 \\
\texttt{ds004010}~\cite{ds004010:1.0.0} & OpenNeuro & 2 & 24 & 24 & 32--64 & 26.46 \\
\texttt{ds004017}~\cite{ds004017:1.0.3} & OpenNeuro & 9 & 21 & 63 & 64 & 11.72 \\
\texttt{ds004018}~\cite{ds004018:2.0.0} & OpenNeuro & 2 & 16 & 32 & 63 & 12.44 \\
\texttt{ds004022}~\cite{ds004022:1.0.0} & OpenNeuro & 1 & 7 & 21 & 18 & 4.70 \\
\texttt{ds004024}~\cite{ds004024:1.0.1} & OpenNeuro & 1 & 13 & 497 & 64 & 54.50 \\
\texttt{ds004040}~\cite{ds004040:1.0.0} & OpenNeuro & 9 & 13 & 26 & 64 & 25.56 \\
\texttt{ds004043}~\cite{ds004043:1.1.0} & OpenNeuro & 2 & 20 & 20 & 63 & 18.23 \\
\texttt{ds004067}~\cite{ds004067:1.0.1} & OpenNeuro & 1 & 80 & 84 & 63 & 59.64 \\
\texttt{ds004075}~\cite{ds004075:1.0.0} & OpenNeuro & 1 & 29 & 115 & 61 & 12.55 \\
\texttt{ds004147}~\cite{ds004147:1.0.2} & OpenNeuro & 1 & 12 & 12 & 31 & 9.61 \\
\texttt{ds004148}~\cite{ds004148:1.0.1} & OpenNeuro & 4 & 60 & 900 & 61 & 74.98 \\
\texttt{ds004151}~\cite{ds004151:1.0.0} & OpenNeuro & 1 & 57 & 57 & 128 & 13.32 \\
\texttt{ds004152}~\cite{ds004152:1.1.2} & OpenNeuro & 1 & 21 & 21 & 31 & 11.45 \\
\texttt{ds004196}~\cite{ds004196:2.0.2} & OpenNeuro & 1 & 4 & 4 & 64 & 1.47 \\
\texttt{ds004252}~\cite{ds004252:1.1.0} & OpenNeuro & 4 & 16 & 16 & 127 & 10.70 \\
\texttt{ds004256}~\cite{ds004256:1.0.5} & OpenNeuro & 4 & 30 & 30 & 64 & 29.00 \\
\texttt{ds004262}~\cite{ds004262:1.0.0} & OpenNeuro & 1 & 21 & 21 & 31 & 8.35 \\
\texttt{ds004264}~\cite{ds004264:1.1.0} & OpenNeuro & 1 & 21 & 21 & 31 & 7.46 \\
\texttt{ds004279}~\cite{ds004279:1.1.2} & OpenNeuro & 6 & 56 & 60 & 62 & 53.73 \\
\texttt{ds004295}~\cite{ds004295:1.0.0} & OpenNeuro & 9 & 26 & 26 & 64 & 34.31 \\
\texttt{ds004315}~\cite{ds004315:1.0.0} & OpenNeuro & 5 & 50 & 50 & 59--63 & 21.10 \\
\texttt{ds004317}~\cite{ds004317:1.0.3} & OpenNeuro & 1 & 50 & 50 & 59 & 37.77 \\
\texttt{ds004324}~\cite{ds004324:1.0.0} & OpenNeuro & 1 & 26 & 26 & 28 & 19.22 \\
\texttt{ds004347}~\cite{ds004347:1.0.0} & OpenNeuro & 1 & 24 & 24 & 64 & 6.38 \\
\texttt{ds004348}~\cite{ds004348:1.0.5} & OpenNeuro & 1 & 9 & 18 & 8 & 85.28 \\
\texttt{ds004350}~\cite{ds004350:2.0.0} & OpenNeuro & 5 & 24 & 236 & 64 & 40.79 \\
\texttt{ds004356}~\cite{ds004356:2.2.1} & OpenNeuro & 2 & 22 & 24 & 32 & 46.27 \\
\texttt{ds004357}~\cite{ds004357:1.0.1} & OpenNeuro & 4 & 16 & 16 & 127 & 11.31 \\
\texttt{ds004362}~\cite{ds004362:1.0.1} & OpenNeuro & 1 & 109 & 1,526 & 64 & 48.53 \\
\texttt{ds004367}~\cite{ds004367:1.0.2} & OpenNeuro & 5 & 40 & 40 & 61--63 & 24.81 \\
\texttt{ds004369}~\cite{ds004369:1.0.1} & OpenNeuro & 2 & 41 & 41 & 4 & 37.33 \\
\texttt{ds004381}~\cite{ds004381:1.0.2} & OpenNeuro & 3 & 18 & 433 & 3--5 & 11.63 \\
\texttt{ds004388}~\cite{ds004388:1.0.0} & OpenNeuro & 1 & 40 & 393 & 63 & 42.84 \\
\texttt{ds004389}~\cite{ds004389:1.0.0} & OpenNeuro & 1 & 26 & 258 & 38 & 30.36 \\
\texttt{ds004395}~\cite{ds004395:2.0.0} & OpenNeuro & 211 & 362 & 5,855 & 125--138 & 8,241.23 \\
\texttt{ds004408}~\cite{ds004408:1.0.8} & OpenNeuro & 1 & 19 & 380 & 8 & 20.59 \\
\texttt{ds004475}~\cite{ds004475:1.0.3} & OpenNeuro & 28 & 30 & 30 & 113--128 & 26.90 \\
\texttt{ds004477}~\cite{ds004477:1.0.2} & OpenNeuro & 6 & 9 & 9 & 64 & 13.56 \\
\texttt{ds004502}~\cite{ds004502:1.0.1} & OpenNeuro & 6 & 38 & 38 & 63 & 73.86 \\
\texttt{ds004504}~\cite{ds004504:1.0.9} & OpenNeuro & 1 & 88 & 88 & 19 & 19.61 \\
\texttt{ds004505}~\cite{ds004505:1.0.4} & OpenNeuro & 3 & 25 & 25 & 120 & 30.40 \\
\texttt{ds004514}~\cite{ds004514:1.1.2} & OpenNeuro & 1 & 12 & 12 & 2 & 14.60 \\
\texttt{ds004515}~\cite{ds004515:1.0.0} & OpenNeuro & 5 & 54 & 54 & 59--63 & 20.61 \\
\texttt{ds004517}~\cite{ds004517:1.0.2} & OpenNeuro & 4 & 7 & 7 & 64 & 7.69 \\
\texttt{ds004532}~\cite{ds004532:1.2.0} & OpenNeuro & 7 & 110 & 137 & 63 & 49.65 \\
\texttt{ds004541}~\cite{ds004541:1.0.0} & OpenNeuro & 1 & 8 & 9 & 58 & 6.10 \\
\texttt{ds004563}~\cite{ds004563:1.0.1} & OpenNeuro & 1 & 40 & 119 & 2 & 61.21 \\
\texttt{ds004572}~\cite{ds004572:1.3.2} & OpenNeuro & 1 & 52 & 516 & 58 & 53.25 \\
\texttt{ds004574}~\cite{ds004574:1.0.0} & OpenNeuro & 3 & 146 & 146 & 63 & 31.04 \\
\texttt{ds004577}~\cite{ds004577:1.0.1} & OpenNeuro & 1 & 103 & 130 & 19 & 22.84 \\
\texttt{ds004579}~\cite{ds004579:1.0.0} & OpenNeuro & 3 & 139 & 139 & 63 & 55.70 \\
\texttt{ds004580}~\cite{ds004580:1.0.0} & OpenNeuro & 3 & 147 & 147 & 63 & 36.51 \\
\texttt{ds004582}~\cite{ds004582:1.0.0} & OpenNeuro & 1 & 73 & 73 & 59 & 34.24 \\
\texttt{ds004584}~\cite{ds004584:1.0.0} & OpenNeuro & 3 & 149 & 149 & 63 & 6.64 \\
\texttt{ds004587}~\cite{ds004587:1.0.0} & OpenNeuro & 1 & 103 & 114 & 59 & 25.51 \\
\texttt{ds004588}~\cite{ds004588:1.2.0} & OpenNeuro & 1 & 42 & 42 & 20 & 4.96 \\
\texttt{ds004595}~\cite{ds004595:1.0.0} & OpenNeuro & 5 & 53 & 53 & 59--63 & 17.08 \\
\texttt{ds004603}~\cite{ds004603:1.1.0} & OpenNeuro & 9 & 37 & 37 & 64 & 30.65 \\
\texttt{ds004621}~\cite{ds004621:1.0.4} & OpenNeuro & 1 & 42 & 167 & 125 & 45.43 \\
\texttt{ds004625}~\cite{ds004625:1.0.2} & OpenNeuro & 3 & 32 & 543 & 120 & 28.58 \\
\texttt{ds004626}~\cite{ds004626:1.0.2} & OpenNeuro & 6 & 52 & 52 & 62 & 21.36 \\
\texttt{ds004657}~\cite{ds004657:1.0.3} & OpenNeuro & 9 & 24 & 119 & 64 & 27.21 \\
\texttt{ds004660}~\cite{ds004660:1.0.2} & OpenNeuro & 1 & 21 & 42 & 32 & 23.79 \\
\texttt{ds004661}~\cite{ds004661:1.1.0} & OpenNeuro & 7 & 17 & 17 & 64 & 10.14 \\
\texttt{ds004706}~\cite{ds004706:1.0.0} & OpenNeuro & 60 & 34 & 298 & 128 & 470.61 \\
\texttt{ds004718}~\cite{ds004718:1.1.2} & OpenNeuro & 1 & 45 & 45 & 58 & 19.36 \\
\texttt{ds004752}~\cite{ds004752:1.0.1} & OpenNeuro & 7 & 15 & 67 & 8--21 & 7.34 \\
\texttt{ds004784}~\cite{ds004784:1.0.4} & OpenNeuro & 6 & 1 & 6 & 128 & 0.54 \\
\texttt{ds004796}~\cite{ds004796:1.1.0} & OpenNeuro & 4 & 79 & 235 & 127 & 44.54 \\
\texttt{ds004802}~\cite{ds004802:1.0.0} & OpenNeuro & 9 & 38 & 38 & 64 & 19.89 \\
\texttt{ds004816}~\cite{ds004816:1.0.1} & OpenNeuro & 2 & 20 & 20 & 63 & 10.71 \\
\texttt{ds004817}~\cite{ds004817:1.0.1} & OpenNeuro & 2 & 20 & 20 & 63 & 11.90 \\
\texttt{ds004840}~\cite{ds004840:1.0.1} & OpenNeuro & 1 & 9 & 51 & 8 & 10.94 \\
\texttt{ds004841}~\cite{ds004841:1.0.1} & OpenNeuro & 6 & 5 & 11 & 64 & 2.51 \\
\texttt{ds004843}~\cite{ds004843:1.0.0} & OpenNeuro & 5 & 6 & 7 & 64 & 2.28 \\
\texttt{ds004844}~\cite{ds004844:1.0.0} & OpenNeuro & 9 & 17 & 68 & 64 & 21.25 \\
\texttt{ds004849}~\cite{ds004849:1.0.0} & OpenNeuro & 1 & 1 & 1 & 64 & 0.54 \\
\texttt{ds004850}~\cite{ds004850:1.0.0} & OpenNeuro & 1 & 1 & 1 & 64 & 0.54 \\
\texttt{ds004851}~\cite{ds004851:2.1.0} & OpenNeuro & 9 & 65 & 65 & 64 & 18.24 \\
\texttt{ds004852}~\cite{ds004852:1.0.0} & OpenNeuro & 1 & 1 & 1 & 64 & 0.54 \\
\texttt{ds004853}~\cite{ds004853:1.0.0} & OpenNeuro & 1 & 1 & 1 & 64 & 0.54 \\
\texttt{ds004854}~\cite{ds004854:1.0.0} & OpenNeuro & 1 & 1 & 1 & 64 & 0.54 \\
\texttt{ds004855}~\cite{ds004855:1.0.0} & OpenNeuro & 1 & 1 & 1 & 64 & 0.54 \\
\texttt{ds004860}~\cite{ds004860:1.0.0} & OpenNeuro & 1 & 31 & 31 & 32 & 16.36 \\
\texttt{ds004902}~\cite{ds004902:1.0.8} & OpenNeuro & 4 & 71 & 213 & 61 & 17.70 \\
\texttt{ds004917}~\cite{ds004917:1.0.1} & OpenNeuro & 1 & 24 & 24 & 64 & 14.58 \\
\texttt{ds004940}~\cite{ds004940:1.0.1} & OpenNeuro & 1 & 22 & 48 & 8 & 36.86 \\
\texttt{ds004942}~\cite{ds004942:1.0.0} & OpenNeuro & 1 & 60 & 60 & 65 & 27.34 \\
\texttt{ds004951}~\cite{ds004951:1.0.0} & OpenNeuro & 2 & 11 & 23 & 63 & 25.79 \\
\texttt{ds004995}~\cite{ds004995:1.0.2} & OpenNeuro & 4 & 20 & 20 & 127 & 16.19 \\
\texttt{ds005079}~\cite{ds005079:2.0.0} & OpenNeuro & 6 & 1 & 60 & 63 & 3.80 \\
\texttt{ds005087}~\cite{ds005087:1.0.1} & OpenNeuro & 2 & 20 & 60 & 63 & 14.45 \\
\texttt{ds005089}~\cite{ds005089:1.0.1} & OpenNeuro & 6 & 33 & 33 & 63 & 62.79 \\
\texttt{ds005095}~\cite{ds005095:1.0.2} & OpenNeuro & 6 & 48 & 48 & 63 & 16.90 \\
\texttt{ds005106}~\cite{ds005106:1.5.0} & OpenNeuro & 1 & 42 & 42 & 32 & 5.52 \\
\texttt{ds005114}~\cite{ds005114:1.0.0} & OpenNeuro & 7 & 91 & 217 & 62--63 & 124.27 \\
\texttt{ds005121}~\cite{ds005121:1.0.2} & OpenNeuro & 1 & 34 & 39 & 58 & 40.53 \\
\texttt{ds005127}~\cite{ds005127:2.0.3} & OpenNeuro & 3 & 16 & 229 & 61 & 171.31 \\
\texttt{ds005131}~\cite{ds005131:1.0.1} & OpenNeuro & 3 & 30 & 30 & 64 & 29.00 \\
\texttt{ds005170}~\cite{ds005170:1.1.2} & OpenNeuro & 7 & 5 & 225 & 115 & 100.96 \\
\texttt{ds005178}~\cite{ds005178:1.0.0} & OpenNeuro & 1 & 5 & 8 & 8 & 55.71 \\
\texttt{ds005185}~\cite{ds005185:1.0.2} & OpenNeuro & 2 & 20 & 198 & 8 & 377.46 \\
\texttt{ds005189}~\cite{ds005189:1.0.2} & OpenNeuro & 1 & 30 & 30 & 62 & 19.33 \\
\texttt{ds005207}~\cite{ds005207:1.0.0} & OpenNeuro & 2 & 5 & 5 & 8 & 57.85 \\
\texttt{ds005262}~\cite{ds005262:1.0.1} & OpenNeuro & 1 & 12 & 186 & 8 & 25.05 \\
\texttt{ds005273}~\cite{ds005273:1.0.0} & OpenNeuro & 1 & 32 & 32 & 61 & 52.54 \\
\texttt{ds005274}~\cite{ds005274:1.0.0} & OpenNeuro & 1 & 18 & 18 & 6 & 1.42 \\
\texttt{ds005280}~\cite{ds005280:1.0.0} & OpenNeuro & 3 & 223 & 669 & 61--63 & 98.77 \\
\texttt{ds005284}~\cite{ds005284:1.0.0} & OpenNeuro & 1 & 26 & 26 & 2 & 2.39 \\
\texttt{ds005285}~\cite{ds005285:1.0.0} & OpenNeuro & 1 & 29 & 116 & 32 & 26.73 \\
\texttt{ds005286}~\cite{ds005286:1.0.0} & OpenNeuro & 1 & 30 & 30 & 32 & 21.16 \\
\texttt{ds005289}~\cite{ds005289:1.0.0} & OpenNeuro & 2 & 39 & 195 & 63 & 16.56 \\
\texttt{ds005291}~\cite{ds005291:1.0.0} & OpenNeuro & 1 & 65 & 65 & 32 & 47.67 \\
\texttt{ds005292}~\cite{ds005292:1.0.0} & OpenNeuro & 2 & 142 & 426 & 2--18 & 64.33 \\
\texttt{ds005293}~\cite{ds005293:1.0.0} & OpenNeuro & 4 & 95 & 570 & 61 & 234.03 \\
\texttt{ds005296}~\cite{ds005296:1.0.1} & OpenNeuro & 1 & 62 & 62 & 30 & 37.20 \\
\texttt{ds005305}~\cite{ds005305:1.0.1} & OpenNeuro & 2 & 165 & 165 & 64 & 14.14 \\
\texttt{ds005307}~\cite{ds005307:1.0.1} & OpenNeuro & 2 & 7 & 73 & 33--65 & 1.58 \\
\texttt{ds005340}~\cite{ds005340:1.0.4} & OpenNeuro & 1 & 15 & 15 & 2 & 35.30 \\
\texttt{ds005342}~\cite{ds005342:1.0.3} & OpenNeuro & 1 & 32 & 32 & 17 & 33.02 \\
\texttt{ds005345}~\cite{ds005345:1.0.1} & OpenNeuro & 1 & 26 & 26 & 64 & 19.98 \\
\texttt{ds005363}~\cite{ds005363:1.0.0} & OpenNeuro & 3 & 43 & 43 & 64 & 41.23 \\
\texttt{ds005383}~\cite{ds005383:1.0.0} & OpenNeuro & 1 & 30 & 240 & 30 & 8.33 \\
\texttt{ds005385}~\cite{ds005385:1.0.3} & OpenNeuro & 5 & 608 & 3,264 & 64 & 169.80 \\
\texttt{ds005406}~\cite{ds005406:1.0.0} & OpenNeuro & 1 & 29 & 29 & 63 & 15.45 \\
\texttt{ds005408}~\cite{ds005408:1.0.1} & OpenNeuro & 1 & 25 & 29 & 2 & 56.87 \\
\texttt{ds005410}~\cite{ds005410:1.0.1} & OpenNeuro & 1 & 81 & 81 & 63 & 22.98 \\
\texttt{ds005416}~\cite{ds005416:1.0.1} & OpenNeuro & 1 & 23 & 23 & 59 & 24.68 \\
\texttt{ds005429}~\cite{ds005429:1.0.0} & OpenNeuro & 1 & 15 & 61 & 62 & 14.39 \\
\texttt{ds005473}~\cite{ds005473:1.0.0} & OpenNeuro & 4 & 29 & 58 & 61 & 14.63 \\
\texttt{ds005486}~\cite{ds005486:1.0.1} & OpenNeuro & 6 & 159 & 445 & 63 & 56.89 \\
\texttt{ds005520}~\cite{ds005520:1.0.1} & OpenNeuro & 6 & 23 & 69 & 62 & 48.87 \\
\texttt{ds005530}~\cite{ds005530:1.0.9} & OpenNeuro & 1 & 17 & 21 & 6 & 144.77 \\
\texttt{ds005540}~\cite{ds005540:1.0.7} & OpenNeuro & 2 & 59 & 103 & 64 & 166.34 \\
\texttt{ds005565}~\cite{ds005565:1.0.3} & OpenNeuro & 1 & 24 & 24 & 30 & 11.44 \\
\texttt{ds005571}~\cite{ds005571:1.0.1} & OpenNeuro & 1 & 24 & 45 & 62 & 28.21 \\
\texttt{ds005586}~\cite{ds005586:2.0.0} & OpenNeuro & 1 & 22 & 22 & 60 & 31.92 \\
\texttt{ds005589}~\cite{ds005589:1.0.3} & OpenNeuro & 7 & 32 & 781 & 115 & 154.42 \\
\texttt{ds005594}~\cite{ds005594:1.0.3} & OpenNeuro & 3 & 16 & 16 & 64 & 12.30 \\
\texttt{ds005620}~\cite{ds005620:1.0.0} & OpenNeuro & 1 & 21 & 202 & 62 & 17.94 \\
\texttt{ds005628}~\cite{ds005628:1.0.0} & OpenNeuro & 1 & 51 & 153 & 8 & 9.49 \\
\texttt{ds005642}~\cite{ds005642:1.0.1} & OpenNeuro & 8 & 21 & 21 & 64 & 18.35 \\
\texttt{ds005648}~\cite{ds005648:1.0.3} & OpenNeuro & 1 & 21 & 21 & 2 & 11.58 \\
\texttt{ds005662}~\cite{ds005662:2.0.1} & OpenNeuro & 2 & 80 & 80 & 64 & 80.47 \\
\texttt{ds005672}~\cite{ds005672:1.0.0} & OpenNeuro & 3 & 3 & 3 & 62 & 4.59 \\
\texttt{ds005697}~\cite{ds005697:1.0.2} & OpenNeuro & 5 & 46 & 46 & 62 & 71.06 \\
\texttt{ds005779}~\cite{ds005779:1.0.1} & OpenNeuro & 1 & 19 & 250 & 62 & 19.78 \\
\texttt{ds005787}~\cite{ds005811:1.0.9} & OpenNeuro & 6 & 19 & 448 & 62 & 23.70 \\
\texttt{ds005795}~\cite{ds005795:1.0.0} & OpenNeuro & 1 & 34 & 39 & 63 & 7.93 \\
\texttt{ds005811}~\cite{ds005811:1.0.9} & OpenNeuro & 6 & 19 & 448 & 62 & 23.70 \\
\texttt{ds005815}~\cite{ds005815:2.0.1} & OpenNeuro & 1 & 20 & 102 & 30 & 20.35 \\
\texttt{ds005841}~\cite{ds005841:1.0.0} & OpenNeuro & 9 & 48 & 288 & 64 & 19.53 \\
\texttt{ds005857}~\cite{ds005857:1.0.0} & OpenNeuro & 46 & 29 & 110 & 128 & 100.76 \\
\texttt{ds005863}~\cite{ds005863:2.0.0} & OpenNeuro & 1 & 127 & 357 & 26 & 50.89 \\
\texttt{ds005866}~\cite{ds005866:1.0.1} & OpenNeuro & 1 & 60 & 60 & 30 & 15.98 \\
\texttt{ds005868}~\cite{ds005868:1.0.1} & OpenNeuro & 1 & 48 & 48 & 30 & 13.09 \\
\texttt{ds005872}~\cite{ds005872:1.0.0} & OpenNeuro & 1 & 1 & 1 & 1 & 0.09 \\
\texttt{ds005876}~\cite{ds005876:1.0.1} & OpenNeuro & 1 & 29 & 29 & 32 & 16.02 \\
\texttt{ds005907}~\cite{ds005907:1.0.0} & OpenNeuro & 43 & 53 & 53 & 33--61 & 14.17 \\
\texttt{ds005932}~\cite{ds005932:1.0.0} & OpenNeuro & 1 & 29 & 29 & 30 & 9.95 \\
\texttt{ds005960}~\cite{ds005960:1.0.0} & OpenNeuro & 1 & 41 & 41 & 61 & 66.91 \\
\texttt{ds006018}~\cite{ds006018:1.2.2} & OpenNeuro & 1 & 127 & 357 & 26 & 50.89 \\
\texttt{ds006033}~\cite{ds006033:1.0.2} & OpenNeuro & 1 & 3 & 5 & 63 & 2.19 \\
\texttt{ds006036}~\cite{ds006036:1.1.0} & OpenNeuro & 1 & 88 & 88 & 19 & 7.72 \\
\texttt{ds006040}~\cite{ds006040:1.0.2} & OpenNeuro & 1 & 28 & 391 & 63 & 38.33 \\
\texttt{ds006095}~\cite{ds006095:1.0.0} & OpenNeuro & 3 & 71 & 1,182 & 120 & 61.10 \\
\texttt{ds006104}~\cite{ds006104:1.0.1} & OpenNeuro & 1 & 24 & 56 & 61 & 50.76 \\
\texttt{ds006110}~\cite{ds006110:1.2.2} & OpenNeuro & 1 & 65 & 124 & 64 & 46.28 \\
\texttt{ds006142}~\cite{ds006142:1.0.2} & OpenNeuro & 5 & 27 & 27 & 64 & 27.61 \\
\texttt{ds006159}~\cite{ds006159:1.0.0} & OpenNeuro & 9 & 14 & 14 & 64 & 14.30 \\
\texttt{ds006171}~\cite{ds006171:1.0.0} & OpenNeuro & 2 & 36 & 104 & 128--138 & 40.88 \\
\texttt{ds006222}~\cite{ds006222:1.0.1} & OpenNeuro & 1 & 69 & 70 & 32 & 52.80 \\
\texttt{ds006260}~\cite{ds006260:1.0.1} & OpenNeuro & 1 & 76 & 366 & 32 & 23.13 \\
\texttt{ds006317}~\cite{ds006317:1.1.1} & OpenNeuro & 7 & 2 & 64 & 115 & 62.13 \\
\texttt{ds006374}~\cite{ds006374:1.0.0} & OpenNeuro & 1 & 36 & 358 & 32 & 31.61 \\
\texttt{ds006386}~\cite{ds006386:1.0.1} & OpenNeuro & 1 & 30 & 180 & 59 & 58.00 \\
\texttt{ds006394}~\cite{ds006394:1.0.5} & OpenNeuro & 1 & 33 & 60 & 16 & 17.70 \\
\texttt{ds006434}~\cite{ds006434:1.2.0} & OpenNeuro & 5 & 66 & 118 & 1--32 & 263.14 \\
\texttt{ds006437}~\cite{ds006437:1.1.0} & OpenNeuro & 9 & 9 & 63 & 64 & 16.80 \\
\texttt{ds006446}~\cite{ds006446:1.0.0} & OpenNeuro & 9 & 29 & 29 & 64 & 18.03 \\
\texttt{ds006465}~\cite{ds006465:2.0.0} & OpenNeuro & 2 & 20 & 80 & 32--126 & 29.39 \\
\texttt{ds006525}~\cite{ds006525:1.0.0} & OpenNeuro & 1 & 34 & 34 & 63 & 5.71 \\
\texttt{ds006547}~\cite{ds006547:1.0.0} & OpenNeuro & 1 & 31 & 31 & 63 & 39.22 \\
\texttt{ds006554}~\cite{ds006554:1.0.0} & OpenNeuro & 1 & 43 & 43 & 62 & 25.93 \\
\texttt{ds006563}~\cite{ds006563:1.0.0} & OpenNeuro & 1 & 12 & 12 & 63 & 12.64 \\
\texttt{ds006593}~\cite{ds006593:1.0.0} & OpenNeuro & 1 & 21 & 21 & 19 & 5.61 \\
\texttt{ds006647}~\cite{ds006647:1.0.1} & OpenNeuro & 4 & 4 & 4 & 64 & 8.68 \\
\texttt{ds006648}~\cite{ds006648:1.0.0} & OpenNeuro & 9 & 47 & 47 & 64 & 91.80 \\
\texttt{ds006695}~\cite{ds006695:1.0.2} & OpenNeuro & 1 & 19 & 19 & 2 & 164.26 \\
\texttt{ds006735}~\cite{ds006735:2.0.0} & OpenNeuro & 3 & 27 & 27 & 32--63 & 38.84 \\
\texttt{ds006768}~\cite{ds006768:1.1.0} & OpenNeuro & 1 & 30 & 210 & 64 & 14.47 \\
\texttt{ds006777}~\cite{ds006777:1.0.0} & OpenNeuro & 9 & 121 & 132 & 64 & 29.76 \\
\texttt{ds006801}~\cite{ds006801:1.0.0} & OpenNeuro & 1 & 21 & 42 & 31 & 6.34 \\
\texttt{ds006803}~\cite{ds006803:1.1.1} & OpenNeuro & 1 & 63 & 126 & 8 & 45.95 \\
\texttt{ds006817}~\cite{ds006817:1.1.0} & OpenNeuro & 8 & 34 & 34 & 64 & 21.68 \\
\texttt{ds006839}~\cite{ds006839:1.0.0} & OpenNeuro & 1 & 36 & 144 & 29 & 26.62 \\
\texttt{ds006840}~\cite{ds006840:1.0.0} & OpenNeuro & 2 & 15 & 128 & 26--28 & 14.78 \\
\texttt{ds006848}~\cite{ds006848:1.0.0} & OpenNeuro & 6 & 30 & 52 & 63 & 47.41 \\
\texttt{ds006861}~\cite{ds006861:1.0.2} & OpenNeuro & 1 & 120 & 239 & 32 & 99.58 \\
\texttt{ds006866}~\cite{ds006866:1.0.0} & OpenNeuro & 6 & 148 & 148 & 62 & 123.35 \\
\texttt{ds006897}~\cite{ds006897:1.0.1} & OpenNeuro & 5 & 41 & 41 & 63 & 47.91 \\
\texttt{ds006921}~\cite{ds006921:1.1.1} & OpenNeuro & 2 & 38 & 152 & 58--63 & 16.96 \\
\texttt{ds006923}~\cite{ds006923:1.0.1} & OpenNeuro & 54 & 138 & 138 & 128 & 27.82 \\
\texttt{ds006945}~\cite{ds006945:1.2.1} & OpenNeuro & 1 & 5 & 14 & 59 & 2.11 \\
\texttt{ds006963}~\cite{ds006963:1.0.1} & OpenNeuro & 2 & 4 & 4 & 64 & 8.71 \\
\texttt{ds006979}~\cite{ds006979:1.1.5} & OpenNeuro & 9 & 53 & 53 & 64 & 76.62 \\
\texttt{ds007006}~\cite{ds007006:1.0.0} & OpenNeuro & 9 & 10 & 50 & 64 & 3.61 \\
\texttt{ds007012}~\cite{ds007012:1.1.1} & OpenNeuro & 5 & 117 & 118 & 64 & 78.24 \\
\texttt{ds007020}~\cite{ds007020:1.0.0} & OpenNeuro & 3 & 94 & 94 & 63 & 4.11 \\
\texttt{ds007052}~\cite{ds007052:1.1.2} & OpenNeuro & 3 & 285 & 285 & 27--29 & 40.01 \\
\texttt{ds007056}~\cite{ds007056:1.1.1} & OpenNeuro & 3 & 286 & 286 & 27--29 & 34.87 \\
\texttt{ds007069}~\cite{ds007069:1.0.0} & OpenNeuro & 3 & 281 & 281 & 27--29 & 54.90 \\
\texttt{ds007096}~\cite{ds007096:1.0.0} & OpenNeuro & 3 & 291 & 291 & 27--29 & 51.76 \\
\texttt{ds007114}~\cite{ds007114:1.0.1} & OpenNeuro & 6 & 28 & 28 & 62 & 40.19 \\
\texttt{ds007137}~\cite{ds007137:1.0.0} & OpenNeuro & 3 & 291 & 291 & 27--29 & 54.44 \\
\texttt{ds007139}~\cite{ds007139:1.0.0} & OpenNeuro & 3 & 292 & 292 & 27--29 & 64.59 \\
\texttt{ds007162}~\cite{ds007162:1.0.0} & OpenNeuro & 2 & 34 & 69 & 63 & 71.82 \\
\texttt{ds007169}~\cite{ds007169:1.0.5} & OpenNeuro & 1 & 18 & 18 & 19 & 5.09 \\
\texttt{ds007172}~\cite{ds007172:1.0.0} & OpenNeuro & 3 & 100 & 501 & 29--32 & 50.98 \\
\texttt{ds007176}~\cite{ds007176:1.0.2} & OpenNeuro & 1 & 45 & 300 & 58 & 26.17 \\
\texttt{ds007180}~\cite{ds007180:1.0.0} & OpenNeuro & 1 & 25 & 25 & 63 & 34.73 \\
\texttt{ds007181}~\cite{ds007181:1.0.1} & OpenNeuro & 2 & 59 & 59 & 19 & 447.89 \\
\texttt{ds007216}~\cite{ds007216:1.2.0} & OpenNeuro & 1 & 24 & 186 & 31 & 33.30 \\
\texttt{ds007262}~\cite{ds007262:1.1.0} & OpenNeuro & 1 & 18 & 18 & 19 & 4.58 \\
\texttt{ds007314}~\cite{ds007314:1.0.0} & OpenNeuro & 1 & 2 & 14 & 32 & 4.89 \\
\texttt{ds007315}~\cite{ds007315:1.0.1} & OpenNeuro & 1 & 2 & 14 & 32 & 4.89 \\
\texttt{ds007327}~\cite{ds007327:1.1.0} & OpenNeuro & 1 & 35 & 105 & 63 & 45.28 \\
\texttt{ds007338}~\cite{ds007338:1.0.0} & OpenNeuro & 1 & 1 & 1 & 129 & 0.09 \\
\texttt{ds007347}~\cite{ds007347:1.0.0} & OpenNeuro & 2 & 5 & 10 & 22--23 & 4.47 \\
\texttt{ds007353}~\cite{ds007353:1.0.0} & OpenNeuro & 6 & 28 & 224 & 62 & 20.76 \\
\texttt{ds007358}~\cite{ds007358:1.0.0} & OpenNeuro & 153 & 2,000 & 6,000 & 8--18 & 276.15 \\
\texttt{ds007427}~\cite{ds007427:1.0.2} & OpenNeuro & 1 & 44 & 44 & 58 & 3.91 \\
\texttt{ds007431}~\cite{ds007431:1.0.0} & OpenNeuro & 3 & 47 & 47 & 64 & 160.17 \\
\texttt{ds007454}~\cite{ds007454:1.0.1} & OpenNeuro & 2 & 39 & 39 & 63 & 34.52 \\
\texttt{ds007521}~\cite{ds007521:1.0.1} & OpenNeuro & 6 & 23 & 46 & 63 & 34.23 \\
\texttt{ds007526}~\cite{ds007526:1.0.2} & OpenNeuro & 1 & 144 & 277 & 60 & 19.49 \\
\texttt{ds007541}~\cite{ds007541} & OpenNeuro & 1 & 32 & 960 & 8 & 10.29 \\
\texttt{ds007554}~\cite{ds007554:1.0.0} & OpenNeuro & 1 & 30 & 515 & 32 & 30.88 \\
\texttt{ds007558}~\cite{ds007558:1.0.0} & OpenNeuro & 1 & 67 & 121 & 19 & 25.85 \\
\texttt{ds007591}~\cite{ds007591:1.0.3} & OpenNeuro & 9 & 3 & 21 & 70 & 6.78 \\
\texttt{ds007615}~\cite{ds007615:1.0.0} & OpenNeuro & 9 & 69 & 192 & 64 & 18.55 \\
\texttt{ds007629}~\cite{ds007629:1.3.0} & OpenNeuro & 4 & 1 & 5 & 64 & 0.99 \\
\texttt{ds007647}~\cite{ds007647:1.0.1} & OpenNeuro & 1 & 40 & 40 & 32 & 15.55 \\
\texttt{ds007648}~\cite{ds007648:1.1.0} & OpenNeuro & 1 & 20 & 20 & 63 & 15.54 \\
\texttt{ds007655}~\cite{ds007655:1.0.2} & OpenNeuro & 1 & 32 & 64 & 62 & 20.40 \\
\texttt{ds007666}~\cite{ds007666:1.0.0} & OpenNeuro & 1 & 55 & 110 & 19 & 23.54 \\
\texttt{ds007667}~\cite{ds007667:1.0.0} & OpenNeuro & 1 & 55 & 110 & 19 & 23.54 \\
\texttt{ds007688}~\cite{ds007688:1.0.0} & OpenNeuro & 9 & 44 & 88 & 64 & 22.75 \\
\texttt{ds007720}~\cite{ds007720:1.0.1} & OpenNeuro & 2 & 5 & 371 & 7--20 & 31.73 \\
\texttt{ds007721}~\cite{ds007721:1.0.1} & OpenNeuro & 1 & 20 & 40 & 2 & 42.79 \\
\texttt{ds007753}~\cite{ds007753:2.0.0} & OpenNeuro & 2 & 41 & 41 & 63 & 25.34 \\
\texttt{ds007808} & OpenNeuro & 13 & 3 & 1,974 & 59--70 & 1,020.05 \\
\texttt{ds007813}~\cite{ds007813:1.0.0} & OpenNeuro & 1 & 4 & 4 & 63 & 1.11 \\
\texttt{ds007822}~\cite{ds007822:1.0.0} & OpenNeuro & 1 & 33 & 33 & 19 & 1.65 \\
\texttt{ds007823}~\cite{ds007823} & OpenNeuro & 2 & 173 & 173 & 19 & 37.22 \\
\texttt{ds007827}~\cite{ds007827:1.0.1} & OpenNeuro & 9 & 99 & 99 & 64 & 44.39 \\
\texttt{ds007864}~\cite{ds007864:1.0.0} & OpenNeuro & 1 & 45 & 84 & 19 & 17.89 \\
\texttt{ds007865}~\cite{ds007865:1.0.0} & OpenNeuro & 1 & 24 & 47 & 19 & 10.19 \\
\texttt{ds007895}~\cite{ds007895:1.0.0} & OpenNeuro & 1 & 22 & 44 & 1 & 17.99 \\
\texttt{ds007949}~\cite{ds007949:1.0.0} & OpenNeuro & 1 & 22 & 44 & 1 & 17.99 \\
\texttt{ds007955}~\cite{ds007955:1.0.0} & OpenNeuro & 1 & 9 & 9 & 8 & 0.45 \\
\texttt{ds007964}~\cite{ds007964} & OpenNeuro & 4 & 19 & 19 & 127 & 10.94 \\
\texttt{ds007968}~\cite{ds007968:1.0.0} & OpenNeuro & 1 & 40 & 40 & 32 & 13.12 \\
\texttt{ds007987}~\cite{ds007987:1.1.0} & OpenNeuro & 1 & 43 & 172 & 8 & 15.42 \\
\texttt{ds008037}~\cite{ds008037:1.0.2} & OpenNeuro & 3 & 123 & 669 & 62 & 115.06 \\
\texttt{ds008062}~\cite{ds008867:1.0.0} & OpenNeuro & 1 & 30 & 30 & 14 & 1.03 \\
\texttt{ds008065}~\cite{ds008065:1.0.1} & OpenNeuro & 1 & 62 & 65 & 2 & 132.37 \\
\texttt{ds008082}~\cite{ds008082:1.0.0} & OpenNeuro & 2 & 173 & 173 & 19 & 37.22 \\
\texttt{ds008083}~\cite{ds008083:1.0.1} & OpenNeuro & 1 & 43 & 43 & 31 & 42.10 \\
\texttt{ds008108} & OpenNeuro & 6 & 142 & 142 & 8--23 & 1,119.61 \\
\texttt{ds008446}~\cite{ds008446:1.0.1} & OpenNeuro & 1 & 20 & 80 & 62 & 20.29 \\
\texttt{ds008465}~\cite{ds008465:1.0.0} & OpenNeuro & 1 & 30 & 239 & 117 & 29.20 \\
\texttt{ds008496}~\cite{ds008496:1.0.3} & OpenNeuro & 1 & 1 & 1 & 14 & 0.85 \\
\texttt{ds008711}~\cite{ds008711:1.0.0} & OpenNeuro & 1 & 64 & 64 & 30 & 27.03 \\
\specialrule{0.3pt}{2pt}{2pt}
MASS~\cite{moo2014mass} & CEAMS & 4 & 28 & 28 & 17--19 & 255.51 \\
\specialrule{0.3pt}{2pt}{2pt}
\texttt{SLPDB}~\cite{PhysioNet-slpdb-1.0.0} & PhysioNet & 3 & 16 & 18 & 1 & 85.62 \\
\texttt{Auditory-EEG}~\cite{physionetauditoryeeg} & PhysioNet & 1 & 20 & 240 & 4 & 11.62 \\
CHB-MIT~\cite{shoeb2009chbmit} & PhysioNet & 7 & 24 & 617 & 18--32 & 820.06 \\
\texttt{MSSVEPDB}~\cite{physionet_mssvepdb} & PhysioNet & 3 & 33 & 235 & 14--16 & 16.81 \\
Sleep-EDF~\cite{kemp2000analysis} & PhysioNet & 2 & 100 & 197 & 2 & 3,849.04 \\
\specialrule{0.3pt}{2pt}{2pt}
TUEG~\cite{obeid2016tuh_eeg} & TUH EEG & 123 & 13,190 & 61,292 & 17--24 & 24,081.15 \\
TUAB~\cite{obeid2016tuh_eeg} & TUH EEG & 85 & 2,323 & 2,983 & 22--23 & 1,137.27 \\
TUAR~\cite{hamid2020tuar} & TUH EEG & 84 & 213 & 310 & 19--24 & 99.98 \\
TUEP~\cite{veloso2017tuep} & TUH EEG & 107 & 200 & 2,298 & 17--24 & 631.85 \\
TUSZ~\cite{obeid2016tuh_eeg} & TUH EEG & 115 & 675 & 7,361 & 17--24 & 1,473.59 \\
\specialrule{0.3pt}{2pt}{2pt}
\texttt{SAA}~\cite{zenodo_saa} & Zenodo & 1 & 18 & 18 & 32 & 15.01 \\
\specialrule{0.3pt}{2pt}{2pt}
Clinical EEG dataset & - & 2,778 & 36,087 & 86,721 & 1--25 & 743,602.60 \\
\end{longtable}
\endgroup

\markright{References}
\bibliography{main}
\end{document}